\documentclass[10pt,twocolumn,letterpaper]{article}

\usepackage[pagenumbers]{cvpr}
\usepackage{placeins}
\usepackage{flafter}
\definecolor{cvprblue}{rgb}{0.21,0.49,0.74}
\usepackage[pagebackref,breaklinks,colorlinks,allcolors=cvprblue]{hyperref}

\def\confName{CVPR}
\def\confYear{2027}

\title{VidCADeau: Operation-Grounded Video-to-CAD Generation with Human-Derived Camera Motion}

\author{
Husam Jubran \qquad J\"urg Alexander Schiffmann\\
Laboratory for Applied Mechanical Design\\
EPFL, Lausanne, Switzerland\\
{\tt\small husam.jubran@epfl.ch}
}

\begin{document}
\maketitle

\begin{abstract}
Recovering editable parametric CAD models from video requires
inferring not only object geometry but also the modeling
operations supported by different viewpoints.
We introduce \emph{VidCADeau}, an operation-grounded
framework that generates executable CadQuery programs
from moving-camera observations.
Our approach combines a pose-conditioned multiview encoder
with causal operation-conditioned visual retrieval,
enabling an autoregressive code model to access visual
evidence relevant to the evolving CAD program.
To further ground this process, we introduce counterfactual
supervision derived from validated edits of source CAD
programs, providing spatial evidence targets and
operation--view observability supervision during training.
We additionally construct a dataset of 9,796 synthetic
100-frame CAD videos using camera trajectories reconstructed
from real human handheld inspections.
On 1,088 independently verified-valid reference objects,
our complete model achieves $95.08 \pm 1.88\%$ strict
scoring validity and a ground-truth-frame F-score@0.05
of $0.2045 \pm 0.0169$ (mean $\pm$ sample standard
deviation across two independent training seeds),
the highest mean values among the four principal
VidCADeau configurations and four external baselines.
By evaluating geometry in its original coordinate frame,
we explicitly account for discrepancies in object scale
and placement, complementing conventional shape-normalized
evaluation.
\end{abstract}

\section{Introduction}
\label{sec:intro}

A three-dimensional surface is not yet an editable design. In parametric computer-aided design (CAD), a part is constructed through a program of primitives, dimensions, and operations that can be revised downstream. Recovering this representation from images is ambiguous: several programs can produce similar silhouettes, and a hole, recess, or fillet may be visible only from particular viewpoints. Earlier work has learned CAD command sequences~\cite{wu2021deepcaddeepgenerativenetwork,xu2022skexgenautoregressivegenerationcad} and generated executable programs from visual inputs~\cite{doris2025cadcoderopensourcevisionlanguagemodel,rukhovich2025cadrecodereverseengineeringcad,kolodiazhnyi2026cadrillemultimodalcadreconstruction}. The challenge is sharper for moving-camera video: the observations are distributed across time, and different construction steps depend on different visual evidence.

Consider reconstructing a bracket whose opening is concealed in several frames but clearly observed in others. A global video descriptor can represent the overall object while failing to preserve the image regions that support a particular \texttt{cut} or \texttt{hole} call. Conversely, retaining more frames does not guarantee that the language model will attend to the relevant ones at the moment the operation is generated. We therefore ask: \emph{can the causally evolving CAD program guide visual retrieval, and can source-program edits provide supervision for where individual operations are evidenced in video?}

\begin{figure*}[t]
  \centering
  \includegraphics[width=0.94\textwidth]{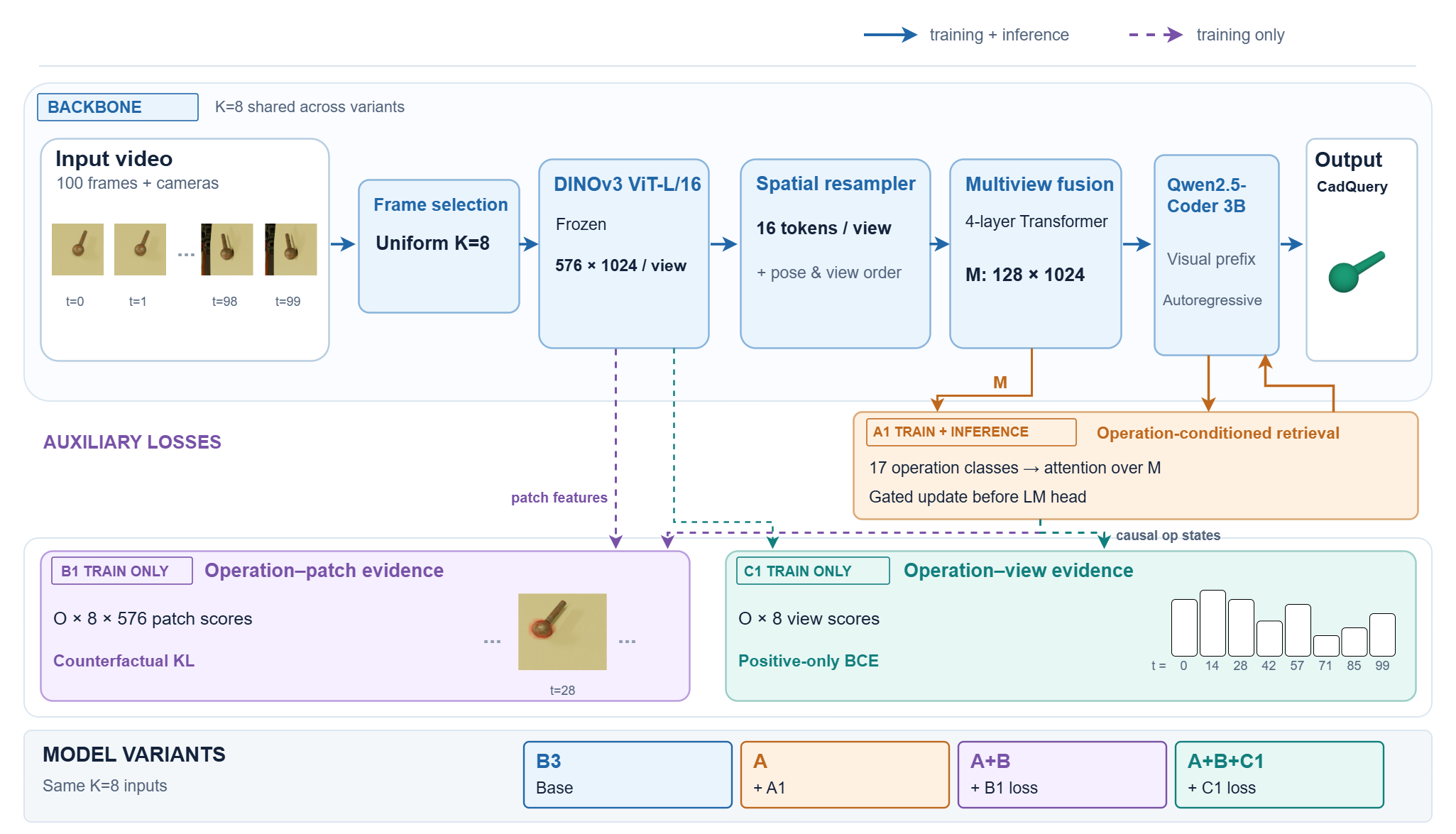}
  \caption{\textbf{Shared architecture and nested model variants.}
  From a 100-frame video, $K=8$ ordered frames and cameras enter frozen
  DINOv3, a learned 16-token-per-view resampler, and a four-layer
  multiview transformer. Its output is the $128\times1024$ visual memory
  $M$, projected as a prefix to Qwen2.5-Coder.
  \textbf{A1} uses predicted CAD-operation context for retrieval at
  training \emph{and} inference. Dashed arrows denote \textbf{B1}
  operation--patch and \textbf{C1} operation--view auxiliary supervision,
  used \emph{only during training}. The fixed $K=8$ variants are
  \textbf{B3}, \textbf{A}, \textbf{A+B}, and \textbf{A+B+C1}.}
  \label{fig:vidcadeau_method}
\end{figure*}

We introduce \textbf{VidCADeau}, illustrated in \cref{fig:vidcadeau_method}. A shared pose-conditioned multiview encoder supplies visual memory to
Qwen2.5-Coder-3B-Instruct~\cite{hui2024qwen25codertechnicalreport}. Our \textbf{A1} module predicts a distribution over source-operation classes from the decoder's current causal state and uses it to retrieve visual context before the language-model head. To train more spatially grounded representations, \textbf{B1} uses independently registered renderings before and after local edits to the source CAD program as patch-evidence targets. \textbf{C1} adds positive-only evidence supervision at the operation--view level. These two heads act \emph{only during training}; no edited render, certified evidence map, or ground-truth next operation is available at inference.

\begin{figure*}[t]
  \centering
  \includegraphics[width=0.86\textwidth]{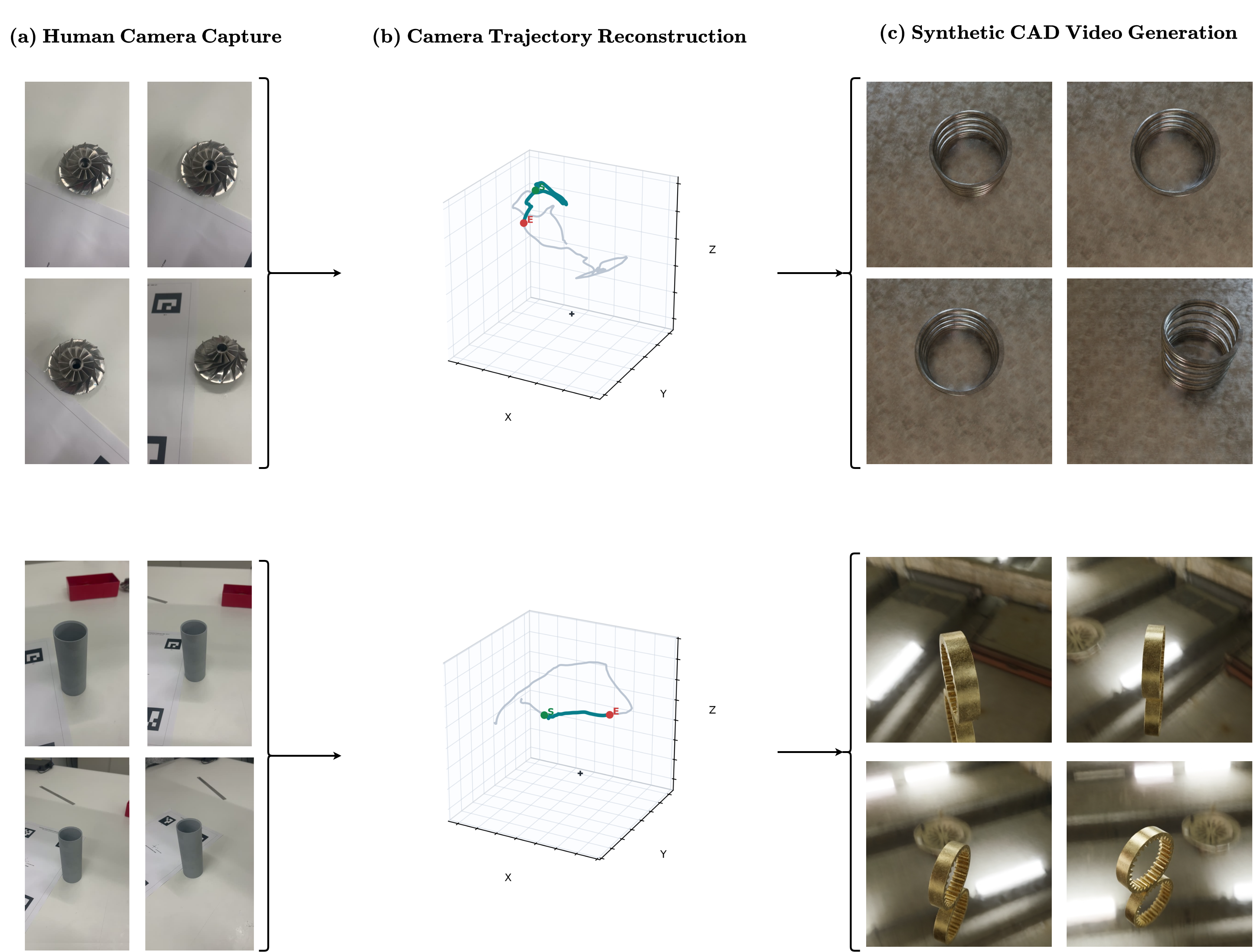}
  \caption{\textbf{Human-derived motion for synthetic CAD videos.}
  (a) Handheld recordings capture how people inspect physical objects.
  (b) Camera motion is reconstructed with COLMAP and registered in an
  object-centric frame using ArUco markers. (c) Replaying each trajectory
  around unrelated BenchCAD parts generates new RGB observations.
  The real videos provide camera motion, \emph{not} the rendered CAD appearance.}
  \label{fig:dataset_traj}
\end{figure*}

We complement the model with human-trajectory-guided video data. Camera paths recovered from real handheld inspections are transferred to source parts from BenchCAD~\cite{zhang2026benchcadcomprehensiveindustrystandardbenchmark}, yielding 9,796 rendered videos with code, geometry, masks, and calibrated cameras (\cref{fig:dataset_traj}). This setting separates realistic variation in how people inspect objects from the synthetic rendering needed for precise CAD supervision. Source-family-disjoint splits test transfer to unseen CAD design families, although some camera trajectories are reused across objects.

Our study compares the nested \textbf{B3}, \textbf{A}, \textbf{A+B}, and \textbf{A+B+C1} variants with CAD-Coder, GenCAD, and Cadrille SFT/RL. The complete model achieves the highest mean strict scoring validity and original-ground-truth-frame F-score on 1,088 verified reference meshes. Crucially, we do not conflate that finding with universal shape superiority: B3 has lower valid-only Chamfer among our variants, and CAD-Coder performs better after independent shape normalization. Both the native input budgets and the evaluation coordinate conventions affect interpretation.

Our contributions are \emph{(i)} causal
operation-conditioned visual retrieval for executable
video-to-CAD generation; \emph{(ii)} spatial
counterfactual and positive-only view supervision
derived from validated local CAD edits; and
\emph{(iii)} a human-motion-guided CAD video dataset
with family-disjoint evaluation, comprising 9,796
videos from 106 industrial CAD families.
The dataset and its generation pipeline will be
made publicly available upon publication of the
peer-reviewed article to facilitate reproducible
research in video-conditioned CAD generation.

\section{Related Work}
\label{sec:related_work}

\paragraph{Parametric and visual-to-CAD generation.}
Learning editable CAD representations builds on programmatic design collections such as Fusion 360 Gallery~\cite{willis2021fusion360gallerydataset}, sequence models such as DeepCAD~\cite{wu2021deepcaddeepgenerativenetwork} and SkexGen~\cite{xu2022skexgenautoregressivegenerationcad}, and geometric reverse-engineering methods such as Point2CAD~\cite{liu2023point2cadreverseengineeringcad}. More recent systems recover executable code from point clouds (CAD-Recode~\cite{rukhovich2025cadrecodereverseengineeringcad}), generate CAD from images (GenCAD~\cite{alam2025gencadimageconditionedcomputeraideddesign}; CAD-Coder~\cite{doris2025cadcoderopensourcevisionlanguagemodel}), or combine image, text, and point-cloud conditioning (Cadrille~\cite{kolodiazhnyi2026cadrillemultimodalcadreconstruction}). CADFusion~\cite{wang2025texttocadgenerationinfusingvisual}
improves text-to-CAD generation by alternating
sequence learning with render-based visual-feedback
training; UniCAD~\cite{chen2026unicadunifiedbenchmarkuniversal} and CADEvolve~\cite{elistratov2026cadevolvecreatingrealisticcad} extend multimodal modeling and program-data generation. We compare against CAD-Coder, GenCAD, and the distinct SFT and RL Cadrille checkpoints. Unlike systems trained primarily to decode a global representation, our method explicitly conditions visual retrieval on a causally predicted source-operation class.

\paragraph{CAD supervision and industrial part families.}
DeepCAD's Onshape-derived collection emphasizes sketch--extrude histories; Text2CAD~\cite{khan2024text2cadgeneratingsequentialcad} adds language descriptions, while CAD-Recode and CADEvolve generate extensive procedural program data. These are valuable resources rather than merely ``random shapes,'' but their command vocabularies and part-family distributions differ. BenchCAD~\cite{zhang2026benchcadcomprehensiveindustrystandardbenchmark} instead provides execution-verified CadQuery programs organized into 106 engineering-oriented design families, including more varied operations. We reuse its \emph{existing} parametric programs and geometry, adding temporal RGB observations with human-derived camera paths; the source CAD designs are not original creations of our dataset pipeline.

\paragraph{Multiview understanding and informative observations.}
Video-language systems such as Video-LLaVA~\cite{lin2024videollavalearningunitedvisual} encode temporally distributed imagery, while DUSt3R~\cite{wang2024dust3rgeometric3dvision} and VGGT~\cite{wang2025vggtvisualgeometrygrounded} model multiview geometry. View-selection research also studies geometric coverage~\cite{chen2026coverageoptimizationcameraview}. 
Particularly relevant contemporaneous work includes
VGGT-CAD~\cite{yu2026vggtcadreconstructingparametriccad},
which combines camera-conditioned multiview features
with geometry-aware, training-free view selection,
and SightCAD~\cite{bali2026lookcanactiveview},
which jointly optimizes feasible-view selection
and a CAD-generating vision--language model using
executed geometric reconstruction rewards.
SightCAD also investigates CAD-parameter visibility.
Unlike these global fusion and input-view selection
approaches, VidCADeau retrieves visual context
conditioned on the causally predicted CAD-operation
class and supervises operation-specific image
patches using registered source-program edits.
Our reported models use fixed, uniformly sampled
frames rather than learned frame selection.
We discuss these contemporaneous methods without
claiming matched experimental results.

\section{Human-Trajectory-Guided CAD Videos}
\label{sec:dataset}

\paragraph{Human camera trajectories.}
We collected 108 handheld phone recordings from
17 participants inspecting objects from six
categories. An A4 calibration mat with four ArUco
markers~\cite{GARRIDOJURADO20142280} anchors
camera poses reconstructed using
COLMAP~\cite{Schonberger_2016_CVPR}.
We register each trajectory to the calibration
mat, express it relative to the object's
bottom-center origin, and normalize translations
by object dimensions for transfer to other parts.
Of the 108 recordings, 103 were successfully
reconstructed, and 97 passed manual curation
(87 unchanged and 10 trimmed).
For synthetic video generation, we select
contiguous 100-pose segments from eligible
trajectories, prioritizing compatibility with
the target CAD object's proportions and
satisfactory camera framing.
The resulting frozen dataset uses 50 distinct
human trajectories, reused across different
CAD objects. Further trajectory-selection
details and reuse statistics are provided
in the appendix.

\
\paragraph{CAD sources and rendering.}
The CAD programs and reference geometry originate
from BenchCAD~\cite{zhang2026benchcadcomprehensiveindustrystandardbenchmark}.
We render 9,796 source parts from its 106
engineering-oriented families under transferred
camera orientations and scale-adjusted translations
in Blender. Each static part is rendered as a
100-frame, $512\!\times\!512$ RGB sequence using
consecutive reconstructed camera poses, accompanied
by per-frame masks, camera metadata, the source
CadQuery program, and STEP/STL geometry.
Original camera timestamps are preserved in the
metadata. PBR materials for the object and
supporting surface are sourced from
ambientCG~\cite{ambientcg}; environment illumination
includes HDRIs from Poly Haven~\cite{polyhaven}.
Geometry, appearance, and human-derived camera
motion are controlled independently.
Additional trajectory distributions, CAD complexity,
and asset provenance are documented in the
appendix.

\paragraph{Splits and ethics.}
The frozen collection contains \textbf{7,391/1,202/1,203}
train/validation/test videos, drawn from respectively
\textbf{80/13/13 non-overlapping CAD source families},
totaling 979,600 original RGB frames.
The splits are disjoint in CAD source families,
human camera trajectory identities, and participant
identities. Camera trajectories may be reused across
multiple CAD objects within the same split.
The human-trajectory collection was approved by the
EPFL Human Research Ethics Committee
(HREC No. HREC000824); informed consent was obtained
from all participants prior to collection.

\section{VidCADeau Method}
\label{sec:method}

\paragraph{Task and visual memory (B3).}
Let $\mathcal V=\{(I_t,\Pi_t)\}_{t=0}^{99}$ be a rendered video and its camera metadata. We generate an executable CadQuery program $c$ conditioned on an ordered subset $\mathcal S$ of $K=8$ frames; uniform sampling yields $\mathcal S=\{0,14,28,42,57,71,85,99\}$. The \textbf{B3} backbone applies a frozen DINOv3 ViT-L/16~\cite{siméoni2025dinov3} to each $384\times384$ RGB frame, obtaining $Z\in\mathbb R^{K\times576\times1024}$. Sixteen learned cross-attention queries independently summarize each frame. A projected 13D camera descriptor (relative 6D rotation, normalized translation, and normalized intrinsics) and a temporal-index embedding condition these tokens. A four-layer, 16-head transformer fuses the resulting $8\times16$ tokens into visual memory $M\in\mathbb R^{128\times1024}$, projected into a continuous prefix for Qwen2.5-Coder-3B-Instruct~\cite{hui2024qwen25codertechnicalreport}. The resampler, pose/fusion modules, visual projector, and Qwen decoder are trainable; DINOv3 remains frozen. Autoregressive code-token cross-entropy defines $\mathcal L_{\mathrm{CAD}}$. No reference CAD, masks, or operation labels are input at test time.

\paragraph{A1: causal operation-conditioned retrieval (A).}
A CAD operation may require a different visual region from the one needed for the preceding operation. At decoder position $t$, the final causal Qwen state $h_t$ is projected to $q_t\in\mathbb R^{1024}$. A classifier predicts a distribution $p_t$ over 17 recognized CadQuery source-call classes; its expected class embedding $e_t=\sum_jp_{t,j}E_j$ conditions cross-attention to $M$. A trainable gated residual updates the decoder state \emph{immediately before its language-model head}:
\begin{equation}
\label{eq:operation_adapter}
\widetilde h_t=h_t+\sigma(g)W_o\operatorname{Attn}
\left(q_t+e_t,M,M\right).
\end{equation}
The adapter operates at decoder positions during both teacher forcing and autoregressive generation. Sparse auxiliary classification $\mathcal L_{\mathrm{op}}$ is computed at up to 16 causal positions immediately before syntactically recognized source-call names. These are \emph{source-code call labels}, not certified CAD feature histories. Crucially, the operation context used by retrieval is \emph{predicted from the current state}; the true future call is never supplied at inference.

\paragraph{B1: registered counterfactual patch evidence (A+B).}
We locally edit an eligible source CadQuery call, render the original and edited shapes with \emph{identical cameras}, and retain only audited pairs with visible silhouette differences. The original rerender must agree with the archived mask (IoU $\geq0.95$), and at least $10^{-4}$ of pixels must change to label a view as evidenced. For certified operation $o$ in view $k$, the absolute foreground-mask difference is pooled onto the $24\times24$ patch grid and normalized to a distribution $d_{o,k}\in\Delta^{575}$. A training-only head compares the adapted causal operation state against the \emph{original spatially indexed} DINO patch features, producing $s_{o,k}\in\mathbb R^{576}$. For the certified-positive set $\mathcal E$,
\begin{equation}
\label{eq:patch_evidence_loss}
\mathcal L_B=\frac{1}{|\mathcal E|}\!
\sum_{(o,k)\in\mathcal E}
D_{\mathrm{KL}}\!\left(d_{o,k}\,\|\,\mathrm{softmax}(s_{o,k})\right).
\end{equation}
The resampled 16-token visual summaries are \emph{not} assumed to be spatial patches. Missing edits, unchanged silhouettes, and unverifiable views remain \emph{unknown}, not negative labels. B1 supervises localized \emph{visible consequences of source edits}, not latent 3D feature histories or every affected surface.

\begin{figure*}[t]
  \centering
  \includegraphics[width=0.96\textwidth]{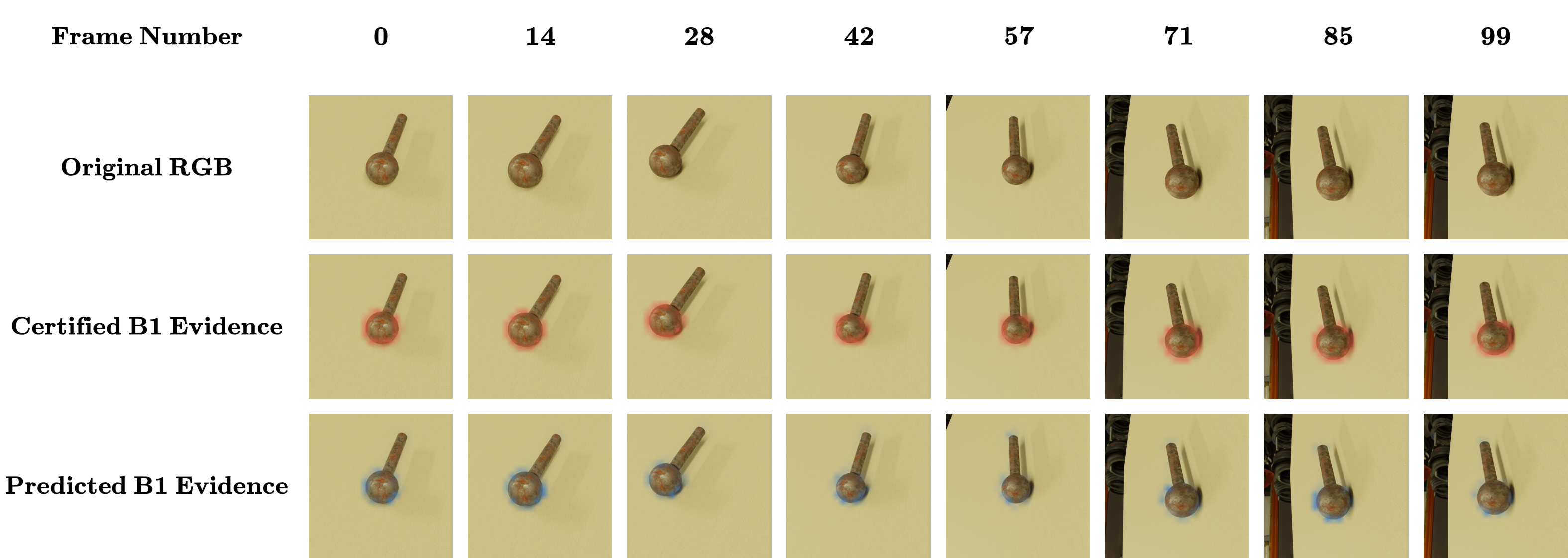}
  \caption{\textbf{Certified and predicted operation-specific evidence.}
  Eight sampled RGB views (top) of a training source at indices
  $0,14,28,42,57,71,85,99$. The red overlays (middle) mark the
  certified visible-change target from a registered local CAD edit;
  blue overlays (bottom) show the B1 auxiliary head's predicted patch
  evidence. These are operation-specific evidence distributions, not
  generic object segmentation, and no certified map is used at inference.}
  \label{fig:b_evidence}
\end{figure*}

\paragraph{C1: positive-only operation--view evidence (A+B+C1).}
For each frame, C1 averages its 576 DINO patch embeddings and combines this view representation with the adapted causal operation state to predict one score for each operation--view pair. A B1-certified visible change gives a \emph{positive} label; all remaining pairs are excluded from masked binary cross-entropy $\mathcal L_{C1}$. No independently verified negatives are used in this reported variant. Thus a uniformly high predictor could also minimize this auxiliary objective: C1 is a \emph{positive-evidence regularizer}, not a calibrated visibility or occlusion detector. It neither selects input frames nor gates inference-time retrieval.

\paragraph{Nested objectives.}
The four variants share identical $K=8$ inputs and backbone, and activate the following terms successively:
\begin{equation}
\label{eq:total_loss}
\mathcal L=\mathcal L_{\mathrm{CAD}}+\lambda_A\mathcal L_{\mathrm{op}}
+\lambda_B\mathcal L_B+\lambda_C\mathcal L_{C1},
\end{equation}
where an active auxiliary weight is $0.05$ (zero when disabled). B3 uses code loss only; A adds A1; A+B additionally trains B1; A+B+C1 additionally trains C1. Certified-cell weighting across distributed workers avoids treating missing evidence as negatives. Counterfactual generation, operation-call alignment, and positive-cell coverage checks are detailed in the appendix.

\section{Experiments}
\label{sec:experiments}

\begin{figure*}[t]
\centering
\includegraphics[width=0.91\textwidth]{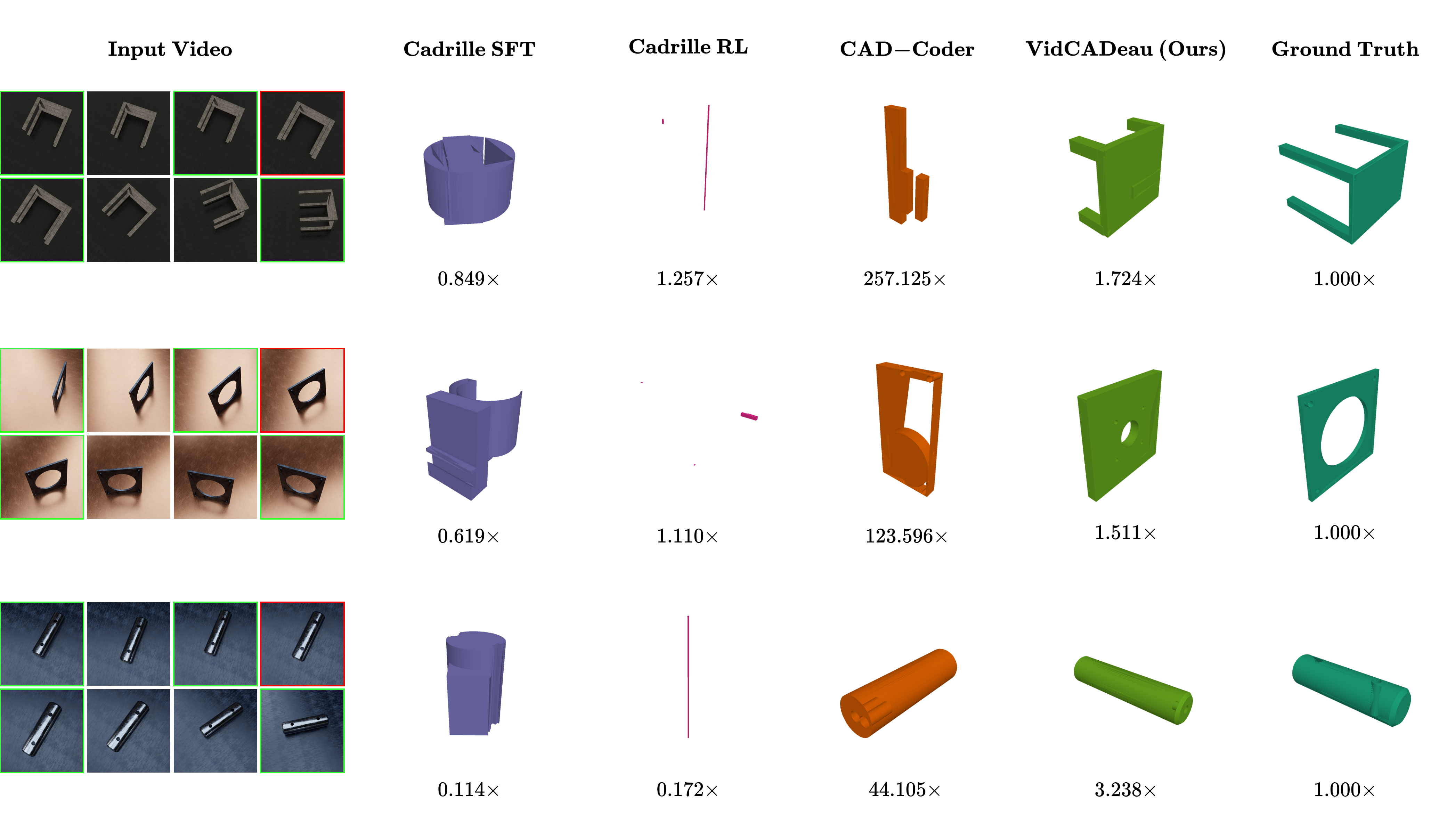}
\caption{\textbf{Qualitative CAD reconstruction on three objects}
(table, fan shroud, clevis pin).
Columns show input video frames, Cadrille SFT/RL,
CAD-Coder, VidCADeau, and ground truth.
In the eight-frame input, red borders
identify the single-frame input to CAD-Coder and GenCAD,
while green borders mark
the four frames used by Cadrille; VidCADeau uses all
eight frames with camera poses.
Numbers below reconstructions indicate visualization-camera
framing multipliers relative to ground truth ($1\times$),
not geometric error metrics.
GenCAD is included in quantitative evaluation but omitted here.}
\label{fig:qualitative_reconstruction}
\end{figure*}

\paragraph{Evaluation population and baselines.}
The original TEST partition contains 1,203 source objects from 13 CAD families not used for training or validation. Independent target-mesh validation identified 115 problematic references; the primary geometry cohort contains the remaining \textbf{1,088 verified-valid reference meshes}. The original test partition informed some evaluation-protocol development and is \emph{not} represented as a completely untouched confirmation set. We compare the four nested variants B3, A, A+B, and A+B+C1 with CAD-Coder~\cite{doris2025cadcoderopensourcevisionlanguagemodel}, corrected GenCAD~\cite{alam2025gencadimageconditionedcomputeraideddesign}, and Cadrille SFT and RL~\cite{kolodiazhnyi2026cadrillemultimodalcadreconstruction}. VidCADeau uses eight RGB frames \emph{plus camera parameters}; Cadrille receives a four-frame observed-video montage, and CAD-Coder and GenCAD each receive one observed RGB image. These native input budgets differ, so cross-system comparisons do \emph{not} isolate the effect of architecture under matched information. GenCAD generates parametric CAD command sequences;
in our evaluation, its predictions are exported to
STL and scored directly. The other evaluated systems
generate CadQuery programs, which are executed in
isolation before geometric scoring. No target
geometry is supplied to baseline inference.

\paragraph{Training protocol.}
All four VidCADeau variants share a frozen DINOv3 encoder, trainable fusion and Qwen decoder, uniform ordered $K=8$ sampling, and a 4,096-token target-program eligibility ceiling: a precomputed plan excludes overlength targets rather than silently truncating them. Training uses AdamW with bf16 distributed optimization; the source configuration specifies $10^{-5}$ learning rate, $0.01$ weight decay, 100 warmup steps, and a cosine learning-rate schedule. All reported
configurations were trained for two epochs, with an
effective batch size of two and 7,030 optimizer
updates. The selected inference checkpoints precede
the completion of the first epoch. Checkpoints are chosen by minimum teacher-forced \emph{validation code loss}, not test geometry. We report two independent seeds (\textbf{42 and 2027}), using the equal-weight mean and \emph{sample} standard deviation of seed-level aggregates. External methods have one evaluated run each, without fabricated standard deviations. Additional reproducibility details, including
effective training-set sizes, resolved optimization
settings, and checkpoint provenance, are provided
in the appendix.

\paragraph{Original-frame geometry and validity.}
A prediction is \emph{strictly scored-valid} when it exports a finite, watertight, positive-volume, nondegenerate mesh, its reference is independently valid, and all required scorer quantities are finite. For corrected GenCAD, native STL validity replaces CadQuery execution success. We sample 4,096 surface points per predicted/reference mesh. In the primary \emph{GT-frame} protocol, both point clouds retain their original coordinates and are expressed in a \emph{shared} reference bounding-box frame: distances are divided by the reference diagonal with no predicted-shape recentering, scale fitting, rotation alignment, or ICP. F-score thresholds $0.05$ and $0.005$ correspond respectively to $5\%$ and $0.5\%$ of that diagonal. Invalid outputs contribute \emph{zero} to full-cohort F-scores ($n=1{,}088$); symmetric nearest-neighbor Chamfer distance (CD) is aggregated \emph{only over scored-valid pairs}. These two aggregates have different denominators and measure different aspects of performance.

\begin{table*}[t]
\centering
\caption{\textbf{Original-GT-frame reconstruction on 1,088 verified-valid references.} VidCADeau: mean $\pm$ sample SD over seeds 42 and 2027; external baselines: single runs. ``Valid'' denotes strict scored-valid coverage (SD in percentage points). F-scores count invalid reconstructions as zero over all 1,088 objects; CD is divided by the GT bounding-box diagonal and averaged over each method's scored-valid pairs. Bold indicates the best mean.}
\label{tab:cad_main_results}
\setlength{\tabcolsep}{4pt}
\small
\begin{tabular}{lrrrr}
\toprule
Method & Valid (\%) $\uparrow$ & GT F@0.05 $\uparrow$ & GT F@0.005 $\uparrow$ & GT CD $\downarrow$\\
\midrule
B3 & 77.90$\pm$21.25 & 0.1670$\pm$0.0195 & 0.0057$\pm$0.0003 & \textbf{0.1930}$\pm$0.0466 \\
A & 85.89$\pm$6.43 & 0.1808$\pm$0.0089 & 0.0070$\pm$0.0001 & 0.2017$\pm$0.0361 \\
A+B & 86.44$\pm$15.01 & 0.1834$\pm$0.0408 & 0.0068$\pm$0.0011 & 0.1981$\pm$0.0239 \\
\textbf{A+B+C1 (ours)} & \textbf{95.08}$\pm$1.88 & \textbf{0.2045}$\pm$0.0169 & \textbf{0.0071}$\pm$0.0002 & 0.2020$\pm$0.0043 \\
\midrule
CAD-Coder & 92.00 & 0.0154 & 0.000029 & 0.2217 \\
Cadrille SFT & 46.60 & 0.0360 & 0.0011 & 0.5400 \\
Cadrille RL & 94.67 & 0.0544 & 0.0019 & 0.5921 \\
GenCAD (corrected) & 11.31 & 0.0019 & 0.000019 & 0.2242 \\
\bottomrule
\end{tabular}
\end{table*}

\paragraph{Main benchmark and ablations.}
\Cref{tab:cad_main_results} shows mean GT F@0.05 increasing across B3 $\rightarrow$ A $\rightarrow$ A+B $\rightarrow$ A+B+C1: $0.1670$, $0.1808$, $0.1834$, and $0.2045$. The complete model attains the highest mean strict scoring coverage (\textbf{95.08 $\pm$ 1.88\%}) and GT F@0.05 (\textbf{0.2045 $\pm$ 0.0169}) across all eight methods; every VidCADeau variant exceeds the four external baselines in mean GT-frame F@0.05 under the tested conventions. The ablation does \emph{not} show a monotonic improvement in every metric: B3 has the lowest valid-only mean GT CD among our variants ($0.1930$ versus $0.2020$ for A+B+C1), and some intermediate models have substantial seed variability. CD is conditioned on successful geometry; A+B+C1's higher scoring coverage therefore changes its evaluated subset. Even an internal common-success comparison does not establish a Chamfer gain over B3. These are descriptive nested ablations, not proof of a separately significant causal effect from every loss.

\begin{table*}[t]
\centering
\caption{\textbf{A+B+C1 versus each external baseline on exactly common-valid sources.} In each row, the baseline and \emph{both} A+B+C1 seeds must be scored-valid on the same objects. Intersections differ across rows and must not be compared as identical cohorts. A+B+C1: mean $\pm$ sample SD across two seeds; baseline: single run. All metrics use the GT frame.}
\label{tab:pairwise_common_valid}
\setlength{\tabcolsep}{4pt}
\small
\begin{tabular}{lrrrrr}
\toprule
Competitor & Shared $n$ & \shortstack{A+B+C1\\GT F@0.05 $\uparrow$} & \shortstack{Competitor\\GT F@0.05 $\uparrow$} & \shortstack{A+B+C1\\GT CD $\downarrow$} & \shortstack{Competitor\\GT CD $\downarrow$} \\
\midrule
CAD-Coder & 905 & \textbf{0.2152}$\pm$0.0227 & 0.0172 & \textbf{0.1931}$\pm$0.0100 & 0.2214 \\
Cadrille SFT & 456 & \textbf{0.2120}$\pm$0.0143 & 0.0795 & \textbf{0.1940}$\pm$0.0044 & 0.5101 \\
Cadrille RL & 929 & \textbf{0.2160}$\pm$0.0243 & 0.0587 & \textbf{0.1929}$\pm$0.0096 & 0.5683 \\
GenCAD & 106 & \textbf{0.2202}$\pm$0.0144 & 0.0179 & \textbf{0.2047}$\pm$0.0060 & 0.2219 \\
\bottomrule
\end{tabular}
\end{table*}

\paragraph{Exact shared-success comparison.}
Methods with different validity rates also have different valid-only CD cohorts. To address that specific selection effect across systems, \cref{tab:pairwise_common_valid} compares A+B+C1 to each competitor on exact common-valid source IDs, requiring \emph{both} of our seeds and the competitor to succeed. A+B+C1 has higher GT F@0.05 and lower GT CD in all four comparisons. The common intersections are substantial for CAD-Coder ($n=905$) and Cadrille RL ($n=929$), but only $n=106$ for GenCAD. These comparisons hold success fixed \emph{within each row}; they do not measure full-population reliability or undo unequal inference input information.

\begin{table*}[t]
\centering
\caption{\textbf{Strict scored-valid reconstruction rates by unseen CAD family.}
Numbers are percentages (mean $\pm$ sample SD in percentage points across
seeds 42 and 2027), using the same independently verified-reference cohort
as \cref{tab:cad_main_results}. Each family has $n$ unique references; gains
are percentage-point differences of means computed before rounding.
The thirteenth test family, cotter pin, has no verified-valid reference
objects in the primary cohort.}
\label{tab:family_validity}
\setlength{\tabcolsep}{7pt}
\footnotesize
\begin{tabular}{lrrrr}
\toprule
CAD family & $n$ & B3 valid (\%) $\uparrow$ & A+B+C1 valid (\%) $\uparrow$ & Gain (pp) $\uparrow$ \\
\midrule
Washer & 92 & $64.13\pm46.12$ & $89.13\pm9.22$ & $+25.00$ \\
Coil spring & 93 & $62.37\pm36.50$ & $91.94\pm8.36$ & $+29.57$ \\
Standoff & 92 & $54.89\pm48.42$ & $92.93\pm0.77$ & $+38.04$ \\
Clevis pin & 93 & $67.20\pm46.38$ & $94.09\pm2.28$ & $+26.88$ \\
U-channel & 81 & $70.37\pm40.16$ & $94.44\pm4.36$ & $+24.07$ \\
Twisted bracket & 92 & $91.30\pm10.76$ & $95.65\pm4.61$ & $+4.35$ \\
Bellows & 93 & $55.91\pm56.26$ & $95.70\pm4.56$ & $+39.78$ \\
Fan shroud & 82 & $94.51\pm0.86$ & $96.34\pm3.45$ & $+1.83$ \\
Rectangular frame & 92 & $91.30\pm7.69$ & $96.74\pm4.61$ & $+5.43$ \\
Heat sink & 93 & $96.24\pm5.32$ & $97.31\pm2.28$ & $+1.08$ \\
Table & 92 & $94.57\pm6.15$ & $98.37\pm2.31$ & $+3.80$ \\
Gridfinity bin & 93 & $93.01\pm9.88$ & $98.39\pm2.28$ & $+5.38$ \\
\bottomrule
\end{tabular}
\end{table*}

\paragraph{Reliability across unseen CAD families.}
The aggregate coverage improvement is not confined to one family:
\cref{tab:family_validity} shows that A+B+C1 has higher \emph{mean}
scored-valid coverage than B3 in all 12 families represented in the
1,088-object verified-reference cohort. Eleven families exceed 90\%
mean scored-valid coverage under A+B+C1; gains are particularly large
for bellows ($+39.78$ percentage points), standoffs ($+38.04$), and
coil springs ($+29.57$). The largest remaining coverage challenge is
washers ($89.13\pm9.22\%$). Importantly, validity is not equivalent
to geometric fidelity: washers obtain GT F@0.05 of only
$0.0979\pm0.0208$, and twisted brackets reach $95.65\%$ mean validity
but GT F@0.05 of $0.1402\pm0.1092$. This family-level analysis
supports a broadly distributed \emph{reliability} gain, not a claim
of improved shape accuracy for every family or in every seed. Full
per-family geometry and evaluator-failure diagnostics are reserved
for the appendix.

\paragraph{Complementary geometric evaluations.}
Our primary GT-frame evaluation measures how
faithfully generated CAD programs reproduce the
reference geometry in a shared coordinate system,
without post-hoc alignment or independent rescaling.
This is particularly relevant to parametric CAD:
two geometrically similar designs may differ
substantially in dimensions, spatial extents, or
placement, affecting their fidelity to the
reference design. Preserving these discrepancies
therefore evaluates end-to-end geometric
consistency rather than shape similarity alone.

We complement this protocol with shape-normalized
evaluation, independently recentering and scaling
each mesh by its own bounding-box diagonal,
without rotation alignment or ICP.
This isolates shape agreement from differences
in translation and overall scale.
Under this protocol, CAD-Coder achieves higher
F@0.05 ($0.4118$ versus $0.2651\pm0.0073$
for A+B+C1) and lower valid-only CD
($0.1014$ versus $0.1179\pm0.0100$).
CAD-Coder's published $\mathrm{IoU}_{\mathrm{best}}$
protocol additionally uses mass-property-based
normalization, principal-axis alignment, and
best-orientation selection
\cite{doris2025cadcoderopensourcevisionlanguagemodel},
and is therefore distinct from our evaluation.

Together, these protocols expose complementary
aspects of reconstruction: VidCADeau achieves
stronger original-coordinate agreement under
the evaluated conditions, while CAD-Coder
performs better after independent shape
normalization. The comparisons use different
visual input budgets and do not establish
architecture superiority under matched inputs.
Complete normalized results and geometric
diagnostics are provided in the appendix.

\paragraph{Qualitative results.}
\Cref{fig:b_evidence} illustrates that the B1
auxiliary head learns to localize operation-specific
visual evidence, with predicted spatial responses
concentrated around regions identified by certified
counterfactual changes. This suggests that the
proposed supervision encourages the model to
associate CAD operations with their corresponding
visual evidence across viewpoints.

\Cref{fig:qualitative_reconstruction} presents
qualitative reconstructions from the evaluated
methods. In the first example, VidCADeau is the
only method to recover the recognizable table
structure, while the competing methods produce
substantially different geometries. Across the
illustrated examples, all approaches exhibit
reconstruction errors, but VidCADeau generally
produces geometry that more closely resembles
the reference design. Notably, the large
differences in visualization-camera adjustments
required for CAD-Coder outputs highlight
discrepancies in reconstructed scale and spatial
extent. These observations are consistent with
our quantitative findings: preserving the
original coordinate frame and independently
normalizing reconstructed shapes can lead to
substantially different evaluations.

\paragraph{Limitations and future work.}
Although our dataset includes a diverse range
of industrial CAD families, the experiments
primarily consider synthetic renderings of
relatively constrained parametric parts.
An important direction is extending VidCADeau
to more complex mechanical assemblies and
industrial components that better reflect
factory-level design complexity.
Furthermore, our current evaluation uses
synthetically rendered videos with human-derived
camera motion, rather than recordings of
physical target objects. Evaluating and
adapting the framework to real-world videos
would provide an important test of its
generalization to realistic materials,
lighting, backgrounds, occlusions, and
camera-estimation uncertainty.

\section{Conclusion}
\label{sec:conclusion}

We presented VidCADeau, an operation-grounded framework
for generating executable parametric CAD programs from
moving-camera videos. By combining causal
operation-conditioned visual retrieval with
counterfactual patch-level supervision and positive-only
operation--view evidence, our approach connects
CAD program generation to the visual observations
supporting individual modeling operations.
We further introduced a dataset of 9,796 synthetic
CAD videos driven by reconstructed human handheld
camera trajectories.

Our complete model achieves the highest mean
strict scoring validity (95.08\%) and GT-frame
F-score@0.05 (0.2045) among the four principal VidCADeau configurations
and four external baselines.
Its reliability improvements extend across all
12 CAD families represented in the verified-reference
evaluation, while qualitative results illustrate
operation-specific visual grounding and improved
reconstruction in challenging examples.
Complementary geometric evaluations highlight the
importance of preserving coordinate-frame fidelity
alongside normalized shape similarity.

Future work will extend this framework to more
complex industrial components and assemblies,
and investigate reconstruction directly from
real-world videos of physical objects.

\section*{LLM Usage Statement}

OpenAI ChatGPT was used to assist with writing and
debugging portions of the research code, discussing
experimental implementation, and drafting and
refining manuscript text based on the authors'
research and findings. The authors directed the
research, conducted and evaluated the experiments,
verified the reported results, and independently
assessed the scientific conclusions. All AI-assisted
content was reviewed and revised by the authors,
who take full responsibility for the present work.

\section*{Acknowledgements}

The authors thank the participants who contributed
to the human camera trajectory acquisition study
and the members of the Laboratory for Applied
Mechanical Design at EPFL for their helpful
discussions and feedback.

\section*{Funding}

This project was co-funded by a Swiss AI Small Grant.
Computational resources were provided by the Swiss
National Supercomputing Centre (CSCS) through the
Swiss AI Initiative.

\section*{Code and Data Availability}

The code, dataset, and data generation pipeline
will be made publicly available upon publication
of the peer-reviewed article.

\clearpage

\appendix

\twocolumn[
    \begin{center}
        \LARGE\bfseries Appendix
    \end{center}
    \vspace{0.5em}
]

\section{Dataset, Trajectories, and Source-Program Coverage}
\label{app:dataset}

\subsection{Source CAD, capture, and rendered release}
The parametric source parts originate from BenchCAD~\cite{zhang2026benchcadcomprehensiveindustrystandardbenchmark}. The frozen VidCADeau release contains 9,796 videos spanning 106 CAD source families. Each example comprises an original CadQuery source program, source reference geometry, a 100-frame RGB video ($512\times512$, 30 frames/s), per-frame foreground masks, and calibrated camera metadata. The observations are synthetically rendered CAD objects viewed along recorded human camera trajectories.

Our acquisition process recorded 108 handheld inspections from 17 participants using an A4 mat with four ArUco markers~\cite{GARRIDOJURADO20142280}; camera paths were reconstructed with COLMAP~\cite{Schonberger_2016_CVPR}. The acquisition ledger reports 103 reconstructed paths and 97 curated paths (87 accepted unchanged, 10 trimmed; six reconstructed paths rejected and five reconstruction failures). These acquisition counts refer to the original camera library rather than independent paths used per CAD video. The frozen render release draws on 50 distinct trajectory IDs. Rendering uses materials from ambientCG~\cite{ambientcg} and the Poly Haven \emph{Studio Small 09} HDRI~\cite{polyhaven}; the appearance statistics below count asset identities recorded in the archive.

\subsection{Source-family, trajectory, and participant partitioning}
\label{app:trajectory_splits}
An audit of \texttt{family\_id}, \texttt{trajectory\_id}, and \texttt{participant\_id} across all 9,796 frozen video records confirms \emph{no cross-split overlap} in source families, trajectory identities, or participants (\cref{tab:sup_split_motion}). The 50 recorded trajectory identities in the release are partitioned into 28 training, 8 validation, and 14 test paths. The rendered release uses 13 of the 17 original acquisition participants, likewise partitioned across splits. A camera path may be reused for multiple rendered CAD objects \emph{within} its split. Thus, test examples combine unseen CAD source families with unseen recorded camera paths and participant identities, while individual videos are not separate human inspections.

\begin{table}[!htbp]
\centering\small
\caption{\textbf{Exact frozen split census.} Counts derive from the 9,796 original source records. There is zero overlap of families, trajectory IDs or participant IDs between splits; video counts represent synthetic CAD renderings.}
\label{tab:sup_split_motion}
\setlength{\tabcolsep}{4pt}
\begin{tabular}{lrrrr}
\toprule
Split & Videos & Families & Paths & Participants \\
\midrule
Training & 7,391 & 80 & 28 & 9 \\
Validation & 1,202 & 13 & 8 & 2 \\
Test & 1,203 & 13 & 14 & 2 \\
\midrule
Total & 9,796 & 106 & 50 & 13 \\
\bottomrule
\end{tabular}
\end{table}

\subsection{Appearance and camera-motion statistics}
The archive-level audit inspected all 9,796 expected sample IDs, with no missing IDs or reported archive-level errors. All examples have 100 RGB and mask entries and use the archived Blender 5.2.1 LTS metadata. The metadata identify 101 distinct object-texture folders, 106 floor-texture folders and 41 HDRI assets. A render occupies about 3.30 seconds between first and last frame timestamps (99 intervals at 30 frames/s). \Cref{tab:sup_video_motion} describes the captured-trajectory segments after transfer to rendered CAD objects, including angular displacement and distance relative to each source CAD bounding-box diagonal.

\begin{table}[!htbp]
\centering\small
\caption{\textbf{Frozen 100-frame clip statistics} ($n=9,796$). Motion measurements describe synthetic \emph{clip segments} after trajectory transfer, not original full human recordings. Paths and radii are normalized by each rendered object's CAD diagonal.}
\label{tab:sup_video_motion}
\setlength{\tabcolsep}{4pt}
\begin{tabular}{lrr}
\toprule
Quantity & Median & P5--P95 \\
\midrule
Angular travel (deg) & 67.06 & 25.39--131.35 \\
Azimuth coverage (deg) & 64.37 & 16.23--184.62 \\
Path length / CAD diagonal & 2.70 & 1.45--5.22 \\
Camera radius / CAD diagonal & 2.75 & 2.01--3.97 \\
Projected 3D box in-frame fraction & 1.00 & 0.86--1.00 \\
\bottomrule
\end{tabular}
\end{table}
The in-frame quantity is based on projected CAD bounding-box corners; it is not binary-mask coverage or visible surface area.

\subsection{Program lengths and representation complexity}
\label{app:source_complexity}
\Cref{tab:sup_complexity} reports distinct measures of source complexity, not interchangeable CAD-operation counts. In particular, AST-recognized API calls reflect static source syntax, not an independently reconstructed modeling history. The 4,096-token training-target ceiling admits 7,030/7,391 training examples and 1,111/1,202 validation examples; 361 training and 91 validation sources lie above the ceiling. A separate exact source-token audit finds 57 test reference programs above that ceiling, all from the coil-spring family. These test references remain in the full 1,203-object reconstruction evaluation: the cap restricts decoder length, not test object inclusion.

\begin{table}[!htbp]
\centering\small
\caption{\textbf{Original source CAD complexity} over 9,796 records; STEP topology entities and STL facets measure different aspects of complexity.}
\label{tab:sup_complexity}
\setlength{\tabcolsep}{3pt}
\begin{tabular}{lrr}
\toprule
Measurement & Mean & Median \\
\midrule
Source Python lines & 26.36 & 21 \\
Static CadQuery API calls & 7.60 & 6 \\
STEP \texttt{ADVANCED\_FACE} entities & 71.30 & 16 \\
STEP \texttt{EDGE\_CURVE} entities & 175.34 & 36 \\
Source STL triangles & 9,297.83 & 2,212 \\
\bottomrule
\end{tabular}
\end{table}

\section{Model, Camera Features, and Evidence Supervision}
\label{app:architecture}

\subsection{Input frames and test-time pose normalization}
\label{app:camera_protocol}
The four main model variants all observe eight ordered frames at indices $[0,14,28,42,57,71,85,99]$ from a 100-frame clip, together with a 13-dimensional camera descriptor per selected view. Inference uses RGB observations and their camera metadata; target meshes, source programs, segmentations, and B1/C1 supervision maps are not model inputs. Input RGB is resized to $384\times384$ and encoded with frozen DINOv3 ViT-L/16 features: 576 patch tokens of width 1,024 per frame~\cite{siméoni2025dinov3}. Sixteen learned spatial-resampling queries per view produce 128 visual tokens in total, after which camera and view-index embeddings and a four-layer multiview Transformer fuse the observations. Qwen2.5-Coder-3B-Instruct autoregressively predicts the CadQuery program~\cite{hui2024qwen25codertechnicalreport}.

Camera-to-world transforms are expressed relative to the \emph{first selected camera}. The 13D descriptor concatenates 6D relative rotations, relative translations normalized by root-mean-square displacement from the first view (with an $\varepsilon$ floor), and the four intrinsics $f_x,f_y,c_x,c_y$ normalized by image width and height. This test-time descriptor is computed from camera metadata without the reference mesh or its bounding-box dimensions; object-centric scaling is used separately when transferring trajectories for rendering.

\subsection{Operation-conditioned visual retrieval (A)}
\label{app:sup_A}
The causal operation adapter operates on each available Qwen hidden state immediately before the final language-model head. It predicts a distribution over 17 syntactically recognized CadQuery call classes; a probability-weighted class embedding conditions cross-attention over the fused 128-token visual memory. The retrieved context enters the decoder state through a trainable gated residual (initial gate logit $-4$). No ground-truth operation identifier is available as an inference-time query, and there is no explicit \texttt{NO\_OPERATION} target class. The labels arise from source-level AST call recognition rather than audited mechanical design histories.

\subsection{Counterfactual patch evidence (B)}
\label{app:sup_B}
Training-only B1 evidence is produced by editing an admissible numeric argument of a source CAD call, executing and validating the edited shape, rendering the original/edited forms under matched cameras, and comparing registered binary foreground masks. The original re-render must agree with the archived mask at IoU $\geq 0.95$; a view is eligible as positive evidence only when the changed-pixel fraction between the registered foreground masks is at least $10^{-4}$ (and the intervention passes the geometric and observability checks). The resulting $24\times24$ patch distribution supervises a head over original DINO patch embeddings at certified positive operation--view cells. Uncertified observations remain \emph{UNKNOWN}, rather than being assigned negative labels. The supervision captures foreground-mask-visible effects of local edits; \cref{tab:sup_evidence_coverage} reports its source-operation coverage.

\begin{table*}[!t]
\centering\small
\caption{\textbf{Certified B1 supervision by source-operation class.} TRAIN calls are source-level recognized instances. Edit records count accepted interventions, and positive observations count certified \emph{record--view} observations; they should not be read as independent object--view examples. Lack of a certificate is UNKNOWN, not an experimentally verified negative. The last column is not summed because a source can contain several operation classes.}
\label{tab:sup_evidence_coverage}
\setlength{\tabcolsep}{7pt}
\begin{tabular}{lrrrr}
\toprule
Operation & TRAIN calls & Certified edit records & Positive record--views & Distinct positive sources \\
\midrule
\texttt{box} & 5,561 & 6,403 & 50,811 & 2,206 \\
\texttt{cboreHole} & 102 & 0 & 0 & 0 \\
\texttt{chamfer} & 2,755 & 129 & 590 & 129 \\
\texttt{cskHole} & 39 & 0 & 0 & 0 \\
\texttt{cut} & 7,111 & 0 & 0 & 0 \\
\texttt{cutBlind} & 640 & 0 & 0 & 0 \\
\texttt{cutThruAll} & 1,500 & 0 & 0 & 0 \\
\texttt{cylinder} & 8,621 & 3,624 & 26,249 & 1,528 \\
\texttt{extrude} & 7,131 & 4,227 & 32,334 & 2,095 \\
\texttt{fillet} & 896 & 34 & 173 & 34 \\
\texttt{hole} & 3,834 & 245 & 1,287 & 236 \\
\texttt{intersect} & 0 & 0 & 0 & 0 \\
\texttt{loft} & 455 & 0 & 0 & 0 \\
\texttt{revolve} & 1,088 & 1,182 & 8,685 & 654 \\
\texttt{sphere} & 279 & 178 & 1,414 & 124 \\
\texttt{sweep} & 602 & 0 & 0 & 0 \\
\texttt{union} & 8,662 & 0 & 0 & 0 \\
\midrule
\textbf{Total} & \textbf{49,276} & \textbf{16,022} & \textbf{121,543} & --- \\
\bottomrule
\end{tabular}
\end{table*}

As shown in \cref{tab:sup_evidence_coverage}, certified evidence covers eight operation classes: \texttt{box}, \texttt{cylinder}, \texttt{extrude}, \texttt{hole}, \texttt{fillet}, \texttt{chamfer}, \texttt{revolve}, and \texttt{sphere}. Approximately 90.0\% of positive record--view observations arise from \texttt{box}, \texttt{extrude}, and \texttt{cylinder}. Certification requires an eligible local parameter edit, geometrically valid edited CAD, registered original and edited renderings, agreement with the archived original mask, and a detectable foreground-mask change. This procedure preferentially captures changes in projected boundaries or foreground occupancy; internal edits and shading-visible changes need not satisfy the mask criterion. The other nine classes have no certified records under these intervention and visibility requirements, without implying intrinsic invisibility. Distinct positive sources are counted separately per class because a source can contain multiple classes.

\subsection{Positive-only operation--view regularizer (C1)}
\label{app:sup_C}
C1 pools DINO patches within each view and combines the view representation with a projected causal operation state. Its training-only positive-evidence objective encourages shared representations to support certified operation--view observations. Uncertified cells are excluded instead of being assigned negative labels. C1 therefore acts as an auxiliary regularizer, not a calibrated positive-versus-negative visibility classifier or an inference-time view selector or gate.

\subsection{Training objectives and sparse-target reduction}
\label{app:sup_objectives}
With $\mathcal L_{\mathrm{CAD}}$ denoting code-token cross-entropy, $\mathcal L_{\mathrm{op}}$ the auxiliary source-call classification loss, $\mathcal L_B$ the certified patch-distribution KL, and $\mathcal L_{C1}$ the masked positive-only view loss, the four original variants use
\begin{align}
\mathcal L_{\mathrm{B3}} &= \mathcal L_{\mathrm{CAD}},\\
\mathcal L_{A} &= \mathcal L_{\mathrm{CAD}} +0.05\mathcal L_{\mathrm{op}},\\
\mathcal L_{AB} &= \mathcal L_A +0.05\mathcal L_B,\\
\mathcal L_{ABC1} &= \mathcal L_{AB}+0.05\mathcal L_{C1}.
\end{align}
Only actual target-code tokens contribute to $\mathcal L_{\mathrm{CAD}}$; visual-prefix and padding positions are ignored. Sparse B/C1 objectives are reduced over eligible certified cells across distributed ranks and accumulation windows. B and C1 are training-only supervision heads; only A changes the autoregressive retrieval path at inference.

\subsection{Optimization and checkpoint provenance}
\label{app:sup_training}
\Cref{tab:sup_train_config} summarizes the shared model and training configuration. The reported runs completed two epochs (7,030 optimizer updates); this explicit execution horizon overrides the inherited ten-epoch general configuration. The six configurations share the eight-frame input protocol, train/validation manifests, and optimizer settings. The source-length eligibility plan contains 7,030 training and 1,111 validation programs; the full split sizes are reported in \cref{tab:sup_split_motion}. Two distributed GPU ranks, one example per rank, and one accumulation step give an effective batch size of two examples per optimizer update. Each configuration is evaluated using its validation-selected checkpoint.

\begin{table}[!htbp]
\centering\footnotesize
\caption{\textbf{Shared architecture and training configuration.} Values reflect the resolved model and optimizer configuration and the verified two-epoch execution horizon, rather than the inherited ten-epoch maximum. The training horizon is distinct from the selected inference checkpoint (\cref{tab:sup_ckpt_provenance}).}
\label{tab:sup_train_config}
\setlength{\tabcolsep}{4pt}
\begin{tabular}{p{0.41\columnwidth}p{0.50\columnwidth}}
\toprule
Setting & Value \\
\midrule
RGB / view input & $8\times384\times384$; ordered K8 frames \\
Vision / decoder & Frozen DINOv3 ViT-L/16; trainable Qwen2.5-Coder-3B-Instruct \\
Visual memory & 16 tokens/view; 128 total, width 1,024 \\
Multiview fusion & 4 Transformer layers, 16 heads \\
Optimizer & AdamW; learning rate $10^{-5}$ \\
Schedule / regularization & 100-step warmup, cosine decay; weight decay 0.01; gradient clip 1.0 \\
Training precision & bfloat16 \\
Distributed batch & 2 GPU ranks, 1 example/GPU, accumulation 1; effective batch 2 \\
Training horizon & 2 epochs; 7,030 optimizer updates \\
Train / validation targets & 7,030 / 1,111 length-eligible programs \\
Token budgets & 4,096 target tokens; 4,096 new generation tokens \\
Auxiliary weights & $0.05$ for enabled A, B and C1 losses \\
Checkpoint choice & Minimum held-out validation code-token loss \\
\bottomrule
\end{tabular}
\end{table}

\Cref{tab:sup_ckpt_provenance} records the actual selected inference checkpoints, including the validation code loss reported at selection. All selected steps precede or equal the completed training horizon; no test score was used to select a checkpoint. Validation code loss is reported to establish checkpoint provenance, not as a geometric comparison between different architectures.

\begin{table*}[!t]
\centering\footnotesize
\caption{\textbf{Completed training and validation-selected inference checkpoints.} Each configuration ran for two epochs (7,030 optimizer updates) for both seeds. Checkpoints minimize teacher-forced validation code loss on the same length-eligible validation cohort. Controls were independently trained and are not inference-time replacements for the original A checkpoint.}
\label{tab:sup_ckpt_provenance}
\setlength{\tabcolsep}{7pt}
\begin{tabular}{lrrrr}
\toprule
 & \multicolumn{2}{c}{Seed 42} & \multicolumn{2}{c}{Seed 2027} \\
\cmidrule(lr){2-3}\cmidrule(lr){4-5}
Configuration & Selected step & Validation loss & Selected step & Validation loss \\
\midrule
B3 & 2,000 & 0.52975 & 3,000 & 0.53186 \\
A & 2,500 & 0.52392 & 3,000 & 0.53913 \\
A+B & 2,500 & 0.53638 & 3,000 & 0.53790 \\
A+B+C1 & 2,500 & 0.53726 & 3,000 & 0.53786 \\
Uniform-query control & 2,500 & 0.53470 & 3,000 & 0.53237 \\
Shuffled-query control & 2,000 & 0.54742 & 3,000 & 0.53498 \\
\bottomrule
\end{tabular}
\end{table*}

\subsection{Controlled retrieval ablations}
\label{app:sup_controls_design}
Two completed controls probe the operation-class contribution to A while retaining the same eight-frame input, causal decoder state, 17-class prediction head, and gated visual-retrieval adapter. In the \emph{uniform-query control} (A-03), the class-embedding mixture uses a uniform distribution, removing token-dependent variation in that mixture. In the \emph{shuffled-query control} (A-04), predicted class probabilities are permuted by a deterministic, absolute-token-position-dependent class-index shift before weighting operation embeddings. This disrupts a fixed semantic correspondence but retains the predictive distribution up to permutation, as well as the rest of the causal query. Neither control uses future target tokens or test-time ground-truth operations. These are separate, fully trained models, with results given in \cref{app:sup_p0_results,tab:sup_op_controls,tab:sup_control_per_seed}.

\section{Evaluation Protocol and Verified Reconstruction Results}
\label{app:experiments}

\subsection{Scored cohorts and common evaluator}
\label{app:metric_protocol}
The family-disjoint held-out test partition contains 1,203 source objects. An independent prediction-blind reference-mesh audit of those 1,203 original target STLs, under the common geometric validity criteria, accepted \textbf{1,088} reference objects and rejected \textbf{115}. The invalid sources comprise 93 cotter pins, 11 fan shrouds and 11 U-channels. All methods are evaluated on the same source-ID set; the primary reconstruction tables use the \emph{identical 1,088 reference-valid IDs} for every method. The full 1,203-source denominator is reported separately in \cref{tab:sup_full_1203}, while the original core comparison is in \cref{tab:sup_main_1088}. The held-out test partition also informed evaluation-protocol development.

For each geometrically valid prediction--reference pair, the common geometric evaluation protocol deterministically samples 4,096 surface points from each mesh, computes precision--recall F-scores at thresholds $\tau\in\{0.005,0.05\}$, and measures symmetric \emph{unsquared} Chamfer distance as the mean of the two directed nearest-neighbor distances. The validity check requires at least four mesh vertices and four triangular faces, finite vertex coordinates, watertight volumetric meshes, and enclosed volume $>10^{-10}$. It also rejects nonpositive bounding-box extents and bounding-box diagonals $\leq 10^{-8}$; every computed geometric scoring quantity must be finite. The shared CadQuery execution pipeline accepts compound and multiple-solid outputs if the resulting triangular mesh satisfies those requirements; STEP export is not mandatory. Successful code execution or STL export alone does not establish scoring validity. GenCAD predicts parametric CAD command sequences that are converted to STL meshes; these outputs are evaluated under the same geometric criteria without requiring CadQuery program execution.

\emph{GT-frame metrics} transform prediction and target by the \emph{same reference} bounding-box diagonal and center; scale and placement disagreements remain. \emph{Shape-normalized metrics} instead center and scale each shape \emph{independently} by its own bounding box before comparison (no ICP or fitted rotation). In both protocols the F-score is zero for missing/invalid predictions when aggregated over all reference-valid sources, while Chamfer is defined only on valid prediction--reference pairs. Therefore, valid-only Chamfer across methods may use different subsets. For the main VidCADeau configurations, means and \emph{sample standard deviations} are across independent seeds 42 and 2027; external released checkpoints are reported as single-run measurements.

\subsection{Core and external results on independently certified references}
\label{app:sup_core_benchmark}
\Cref{tab:sup_main_1088} compares the four original VidCADeau configurations against CAD-Coder~\cite{doris2025cadcoderopensourcevisionlanguagemodel}, GenCAD~\cite{alam2025gencadimageconditionedcomputeraideddesign}, and the distinct Cadrille SFT and RL checkpoints~\cite{kolodiazhnyi2026cadrillemultimodalcadreconstruction}. Each external checkpoint uses its supported native observations: CAD-Coder and GenCAD receive one RGB frame, Cadrille SFT/RL receive a four-frame montage, and VidCADeau receives eight RGB frames with camera descriptors. These comparisons evaluate the available methods under their respective input and training protocols, not an equal-input-budget architecture ablation.
\begin{table*}[!t]
\centering\footnotesize
\caption{\textbf{Complete reconstruction comparison on the identical 1,088 reference-valid sources.} Valid is strict scored-valid rate (\%). F@0.05 includes missing/invalid predictions as zero. Chamfer is computed on each method's own scored-valid subset, so its denominator can differ. GT is the original coordinate frame; Shape uses independent bounding-box normalization. VidCADeau rows report mean $\pm$ sample SD of the two seeds; external baseline rows are single fixed-model evaluations. These are not equal-input-budget comparisons.}
\label{tab:sup_main_1088}
\setlength{\tabcolsep}{5pt}
\begin{tabular}{lrrrrr}
\toprule
Method & Valid (\%) & GT F@0.05$\uparrow$ & GT CD$\downarrow$ & Shape F@0.05$\uparrow$ & Shape CD$\downarrow$ \\
\midrule
B3 & 77.90$\pm$21.25 & 0.1670$\pm$0.0195 & 0.1930$\pm$0.0466 & 0.2349$\pm$0.0314 & 0.1163$\pm$0.0101 \\
A & 85.89$\pm$6.43 & 0.1808$\pm$0.0089 & 0.2017$\pm$0.0361 & 0.2329$\pm$0.0011 & 0.1223$\pm$0.0023 \\
A+B & 86.44$\pm$15.01 & 0.1834$\pm$0.0408 & 0.1981$\pm$0.0239 & 0.2334$\pm$0.0083 & 0.1190$\pm$0.0068 \\
A+B+C1 & 95.08$\pm$1.88 & 0.2045$\pm$0.0169 & 0.2020$\pm$0.0043 & 0.2651$\pm$0.0073 & 0.1179$\pm$0.0100 \\
\midrule
CAD-Coder & 92.00 & 0.0154 & 0.2217 & 0.4118 & 0.1014 \\
Cadrille SFT & 46.60 & 0.0360 & 0.5400 & 0.1231 & 0.1128 \\
Cadrille RL & 94.67 & 0.0544 & 0.5921 & 0.1037 & 0.1823 \\
GenCAD (corrected) & 11.31 & 0.0019 & 0.2242 & 0.0299 & 0.1271 \\
\bottomrule
\end{tabular}
\end{table*}

GenCAD produced 123 score-valid meshes on the 1,088 valid-reference objects (11.31\%). Among all 1,203 test IDs, 1,003 had no native STL, 77 raised a scorer-reported \texttt{ValueError}, and 123 were strictly valid. These are the observed export and scoring outcomes; the records do not isolate failures in command prediction from subsequent CAD construction or export.

\Cref{tab:sup_core_per_seed} gives the per-seed counts and F-scores underlying the two-run summaries in \cref{tab:sup_main_1088}.
\begin{table}[!htbp]
\centering\footnotesize
\caption{\textbf{Per-seed original configurations on 1,088 reference-valid objects.} F-scores use the fixed reference-valid denominator, assigning zero to missing or invalid predictions.}
\label{tab:sup_core_per_seed}
\setlength{\tabcolsep}{3pt}
\begin{tabular}{lrrrrr}
\toprule
Model & Seed & Valid $n$ & Valid (\%) & GT F@0.05 & Shape F@0.05 \\
\midrule
B3 & 42 & 684 & 62.87 & 0.1532 & 0.2128 \\
B3 & 2027 & 1,011 & 92.92 & 0.1808 & 0.2571 \\
A & 42 & 885 & 81.34 & 0.1745 & 0.2336 \\
A & 2027 & 984 & 90.44 & 0.1871 & 0.2321 \\
A+B & 42 & 825 & 75.83 & 0.1545 & 0.2276 \\
A+B & 2027 & 1,056 & 97.06 & 0.2122 & 0.2392 \\
A+B+C1 & 42 & 1,020 & 93.75 & 0.2164 & 0.2599 \\
A+B+C1 & 2027 & 1,049 & 96.42 & 0.1926 & 0.2703 \\
\bottomrule
\end{tabular}
\end{table}

A+B+C1 increases mean strict validity from 77.90\% (B3) to \textbf{95.08$\pm$1.88\%}, a \textbf{17.19-percentage-point} gain computed from unrounded rates. Its all-cohort GT F@0.05 rises from 0.1670 to \textbf{0.2045$\pm$0.0169} (approximately 22.5\% relative). The complete configuration also achieves high validity in both runs (\cref{tab:sup_core_per_seed}). Mean valid-only GT Chamfer is 0.2020 for A+B+C1 versus 0.1930 for B3, distinguishing reliable geometry production from geometry accuracy conditional on success. The complementary shape-normalized evaluation favors CAD-Coder over A+B+C1 in F@0.05 (0.4118 vs.~0.2651) and valid-only Chamfer; the two protocols capture different aspects of reconstruction quality.

For completeness, \cref{tab:sup_full_1203} reports scores over all 1,203 test sources, retaining the 115 invalid references in the fixed denominator.
\begin{table}[!htbp]
\centering\footnotesize
\caption{\textbf{Full, unfiltered 1,203-source test cohort.} Invalid reference meshes are retained in the denominator and cannot produce a scored-valid pair under this metric contract. VidCADeau entries are two-seed means; fixed competitor entries have one evaluation.}
\label{tab:sup_full_1203}
\setlength{\tabcolsep}{5pt}
\begin{tabular}{lrrr}
\toprule
Method & Valid (\%) & GT F@0.05 & Shape F@0.05 \\
\midrule
B3 & 70.45 & 0.1510 & 0.2125 \\
A & 77.68 & 0.1635 & 0.2106 \\
A+B & 78.18 & 0.1658 & 0.2111 \\
A+B+C1 & 85.99 & 0.1849 & 0.2398 \\
\midrule
CAD-Coder & 83.21 & 0.0140 & 0.3724 \\
Cadrille SFT & 42.14 & 0.0326 & 0.1113 \\
Cadrille RL & 85.62 & 0.0492 & 0.0938 \\
GenCAD & 10.22 & 0.0017 & 0.0271 \\
\bottomrule
\end{tabular}
\end{table}

\subsection{Strictly paired geometric comparisons}
\label{app:sup_pairwise}
Because validity differs among methods, \cref{tab:sup_pairwise} compares geometry on source-ID intersections for which both A+B+C1 seeds and the indicated competitor have scored-valid meshes. These matched-success comparisons supplement, rather than replace, the all-source results in \cref{tab:sup_main_1088}.
\begin{table*}[!t]
\centering\footnotesize
\caption{\textbf{GT-frame geometry on exact common-valid source-ID intersections.} For each competitor, it and \emph{both} A+B+C1 seeds must succeed; intersection size $n$ varies by row. The two VidCADeau seed values are averaged with sample SD; the competitor is evaluated once on the exact same IDs. These conditional results are complements to full-cohort validity, not replacements.}
\label{tab:sup_pairwise}
\setlength{\tabcolsep}{5pt}
\begin{tabular}{lrrrrr}
\toprule
Competitor & Shared $n$ & A+B+C1 GT F@0.05 & Competitor GT F@0.05 & A+B+C1 GT CD & Competitor GT CD \\
\midrule
CAD-Coder & 905 & 0.2152$\pm$0.0227 & 0.0172 & 0.1931$\pm$0.0100 & 0.2214 \\
Cadrille SFT & 456 & 0.2120$\pm$0.0143 & 0.0795 & 0.1940$\pm$0.0044 & 0.5101 \\
Cadrille RL & 929 & 0.2160$\pm$0.0243 & 0.0587 & 0.1929$\pm$0.0096 & 0.5683 \\
GenCAD & 106 & 0.2202$\pm$0.0144 & 0.0179 & 0.2047$\pm$0.0060 & 0.2219 \\
\bottomrule
\end{tabular}
\end{table*}

On these exact common-valid source-ID sets, A+B+C1 achieves higher GT F@0.05 and lower GT Chamfer than all four external competitors. The intersection with GenCAD contains 106 objects; paired geometric comparisons complement the full-cohort validity and F-score results without conflating different success sets.

\subsection{Controlled retrieval ablations}
\label{app:sup_p0_results}
\Cref{tab:sup_op_controls} reports the uniform-query and shuffled-query controls on the same 1,088 reference-valid objects as the original models. Both controls were independently trained and evaluated across the complete 1,203-source test partition for seeds 42 and 2027. The interventions are described in \cref{app:sup_controls_design}, with checkpoint provenance in \cref{tab:sup_train_config,tab:sup_ckpt_provenance}.

\begin{table*}[!t]
\centering\footnotesize
\caption{\textbf{Controlled retrieval ablations on 1,088 reference-valid objects.} Original A is the reference configuration, the uniform-query control replaces the predicted operation-class mixture, and the shuffled-query control permutes class coordinates by causal token position. All rows give two-seed mean $\pm$ sample SD. GT and Shape refer to the two normalization protocols in \cref{app:metric_protocol}; CD is valid-only.}
\label{tab:sup_op_controls}
\setlength{\tabcolsep}{6pt}
\begin{tabular}{lrrrr}
\toprule
Model & Valid (\%) & GT F@0.05 & GT CD & Shape F@0.05 \\
\midrule
Original A & 85.89$\pm$6.43 & 0.1808$\pm$0.0089 & 0.2017$\pm$0.0361 & 0.2329$\pm$0.0011 \\
Uniform-query control & 89.29$\pm$4.87 & 0.1827$\pm$0.0013 & 0.2172$\pm$0.0389 & 0.2363$\pm$0.0238 \\
Shuffled-query control & 97.98$\pm$1.17 & 0.2182$\pm$0.0164 & 0.2108$\pm$0.0354 & 0.2795$\pm$0.0729 \\
\bottomrule
\end{tabular}
\end{table*}

The uniform-query control attains 89.29$\pm$4.87\% validity and 0.1827$\pm$0.0013 GT F@0.05, close to original A. The shuffled-query control achieves 97.98$\pm$1.17\% validity and 0.2182$\pm$0.0164 GT F@0.05, exceeding both original A and A+B+C1 on these aggregate measures. Original A has lower mean valid-only GT Chamfer than either control (0.2017 vs.~0.2172 and 0.2108), while A+B+C1 has lower GT Chamfer than the shuffled control (0.2020 vs.~0.2108). The per-seed measurements in \cref{tab:sup_control_per_seed} confirm the shuffled-query improvement in validity and F-score across both runs. Together, these independently trained controls show that the retrieval architecture can also learn effective alternative query representations, motivating further study of operation semantics and optimization dynamics rather than establishing that fixed operation-class correspondence is necessary.

\Cref{tab:sup_control_per_seed} also provides the individual validity counts and F-scores for each retrieval control, complementing the original runs in \cref{tab:sup_core_per_seed}.
\begin{table*}[!t]
\centering\footnotesize
\caption{\textbf{Per-seed retrieval controls on 1,088 reference-valid sources.} Valid $n$ counts scored-valid reconstructions; GT and Shape F@0.05 use the fixed 1,088-object denominator. GT CD is the mean unsquared Chamfer distance over each seed's own scored-valid prediction--reference pairs.}
\label{tab:sup_control_per_seed}
\setlength{\tabcolsep}{7pt}
\begin{tabular}{lrrrrrr}
\toprule
Control & Seed & Valid $n$ & Valid (\%) & GT F@0.05 & GT CD & Shape F@0.05 \\
\midrule
Uniform query & 42 & 934 & 85.85 & 0.1837 & 0.1897 & 0.2531 \\
Uniform query & 2027 & 1,009 & 92.74 & 0.1818 & 0.2447 & 0.2194 \\
Shuffled query & 42 & 1,075 & 98.81 & 0.2298 & 0.1858 & 0.3310 \\
Shuffled query & 2027 & 1,057 & 97.15 & 0.2066 & 0.2358 & 0.2279 \\
\bottomrule
\end{tabular}
\end{table*}

\subsection{Reliability across the 12 reference-valid test families}
\label{app:sup_family}
\Cref{tab:sup_family_validity} breaks down B3 and A+B+C1 scored validity by reference-valid CAD family and training seed.
\begin{table*}[!t]
\centering\footnotesize
\caption{\textbf{Per-seed scored-valid rates (\%) across 12 reference-valid TEST CAD families}. $n$ is the number of distinct reference-valid CAD objects per family, not 100 video frames. The last column gives the two-seed \emph{mean} A+B+C1-minus-B3 difference in percentage points. A positive mean does not imply positive differences within each seed. Cotter pins have no certified-valid target STL in this cohort.}
\label{tab:sup_family_validity}
\setlength{\tabcolsep}{5pt}
\begin{tabular}{lrrrrrr}
\toprule
Family & $n$ & B3/42 & B3/2027 & A+B+C1/42 & A+B+C1/2027 & Mean gain (pp) \\
\midrule
Bellows & 93 & 16.13 & 95.70 & 92.47 & 98.92 & 39.78 \\
Clevis pin & 93 & 34.41 & 100.00 & 92.47 & 95.70 & 26.88 \\
Coil spring & 93 & 36.56 & 88.17 & 86.02 & 97.85 & 29.57 \\
Fan shroud & 82 & 95.12 & 93.90 & 93.90 & 98.78 & 1.83 \\
Gridfinity bin & 93 & 100.00 & 86.02 & 96.77 & 100.00 & 5.38 \\
Heat sink & 93 & 100.00 & 92.47 & 95.70 & 98.92 & 1.08 \\
Rectangular frame & 92 & 96.74 & 85.87 & 93.48 & 100.00 & 5.43 \\
Standoff & 92 & 20.65 & 89.13 & 92.39 & 93.48 & 38.04 \\
Table & 92 & 98.91 & 90.22 & 96.74 & 100.00 & 3.80 \\
Twisted bracket & 92 & 83.70 & 98.91 & 92.39 & 98.91 & 4.35 \\
U-channel & 81 & 41.98 & 98.77 & 97.53 & 91.36 & 24.07 \\
Washer & 92 & 31.52 & 96.74 & 95.65 & 82.61 & 25.00 \\
\bottomrule
\end{tabular}
\end{table*}

A+B+C1 improves \emph{mean} strict validity over B3 in all 12 represented reference-valid CAD families (\cref{tab:sup_family_validity}), including bellows (+39.78 percentage points), standoffs (+38.04), and coil springs (+29.57). Individual runs vary: the full model improves seven families in seed 42 and eight in seed 2027, with one tie in the latter. These results demonstrate broad family-level gains in the two-seed means while retaining the per-seed variability evident in the table.

\subsection{Geometry diagnostics and interpretation}
\label{app:sup_geo_diagnostics}
\Cref{tab:sup_geo_diag} reports bounding-box dimension error, bounding-box-center displacement, and fine-tolerance F-score on the same reference cohort. Let $\mathbf d_p,\mathbf d_g\in\mathbb R^3$ denote the predicted and reference axis-aligned bounding-box extents, and $\mathbf c_p,\mathbf c_g$ their bounding-box centers. The scorer defines
\begin{equation}
\label{eq:sup_bbox_diagnostics}
 e_{\mathrm{bbox}}=\frac{\|\mathbf d_p-\mathbf d_g\|_2}{\|\mathbf d_g\|_2},\quad
 e_{\mathrm{center}}=\frac{\|\mathbf c_p-\mathbf c_g\|_2}{\|\mathbf d_g\|_2}.
\end{equation}
These metrics assess object dimensions and bounding-box-center position in the common CAD coordinate frame; $\mathbf c$ is not a volume or surface centroid.
\begin{table}[!htbp]
\centering\footnotesize
\caption{\textbf{Additional scorer-defined geometry diagnostics on the 1,088-reference cohort.} Dimension-vector relative $L_2$ error and bounding-box-center displacement, defined in \cref{eq:sup_bbox_diagnostics}, are averaged over each model's own scored-valid subset; GT F@0.005 gives all-cohort, failure-zero fine-detail agreement. These diagnostics do not constitute a rotation/shape-error decomposition.}
\label{tab:sup_geo_diag}
\setlength{\tabcolsep}{3pt}
\begin{tabular}{lrrr}
\toprule
Method & BBox rel. error & BBox ctr. / GT diag. & GT F@0.005 \\
\midrule
B3 & 0.9552$\pm$0.2058 & 0.2276$\pm$0.0944 & 0.0057$\pm$0.0003 \\
A & 1.0485$\pm$0.2595 & 0.2365$\pm$0.0700 & 0.0070$\pm$0.0001 \\
A+B & 0.9909$\pm$0.1306 & 0.2572$\pm$0.0038 & 0.0068$\pm$0.0011 \\
A+B+C1 & 1.0251$\pm$0.0067 & 0.2770$\pm$0.0687 & 0.0071$\pm$0.0002 \\
CAD-Coder & 0.9883 & 0.1481 & $2.88\times10^{-5}$ \\
Cadrille SFT & 2.7170 & 0.2848 & 0.0011 \\
Cadrille RL & 2.3782 & 0.3809 & 0.0019 \\
GenCAD & 0.9842 & 0.1674 & $1.88\times10^{-5}$ \\
\bottomrule
\end{tabular}
\end{table}

\Cref{tab:sup_geo_diag} complements the primary metrics with dimensional, positional, and fine-tolerance agreement. GT F@0.005 remains low across methods (0.0071 for A+B+C1), highlighting the distinction between obtaining valid CAD geometry and precisely recovering local details. Executable CadQuery programs provide a parametric representation for subsequent modification; quantitative downstream edit fidelity remains an avenue for future evaluation.

\subsection{Evidence and evaluation scope}
\label{app:sup_limits}
VidCADeau reconstructs executable CAD programs from synthetically rendered parts viewed along recorded human camera trajectories. Its intervention-based B1 targets certify registered foreground-mask changes for eligible source edits, and C1 uses positive operation--view observations as training-only regularization (\cref{app:sup_B,app:sup_C}). Together, these provide conservative spatial supervision without treating uncertified observations as verified negatives.

Our evaluation examines scored validity and both original-coordinate and independently shape-normalized geometry. External checkpoints use their supported native observations, and the six trained configurations are reported with per-seed results and sample standard deviations (\cref{app:sup_core_benchmark,app:sup_p0_results}). The held-out test partition also informed evaluation-protocol development (\cref{app:metric_protocol}).

The retrieval controls motivate further investigation of learned query representations and operation-semantic alignment. Future directions include real-object video reconstruction, alternative camera-motion protocols, finer geometric detail, and quantitative downstream editing fidelity for generated CAD programs.

\FloatBarrier

% Section D. Supplementary visualizations (all images supplied separately in Overleaf).
\section{Additional Visualizations}
\label{app:sup_visualizations}
This section complements the quantitative results with examples of human camera trajectory transfer, certified operation-specific supervision, and reconstruction reliability across CAD families.

\subsection{Human camera trajectory reconstruction and transfer}
\label{app:sup_vis_trajectory}
\begin{figure*}[!tp]
    \centering
    \includegraphics[width=\textwidth,height=0.72\textheight,keepaspectratio]{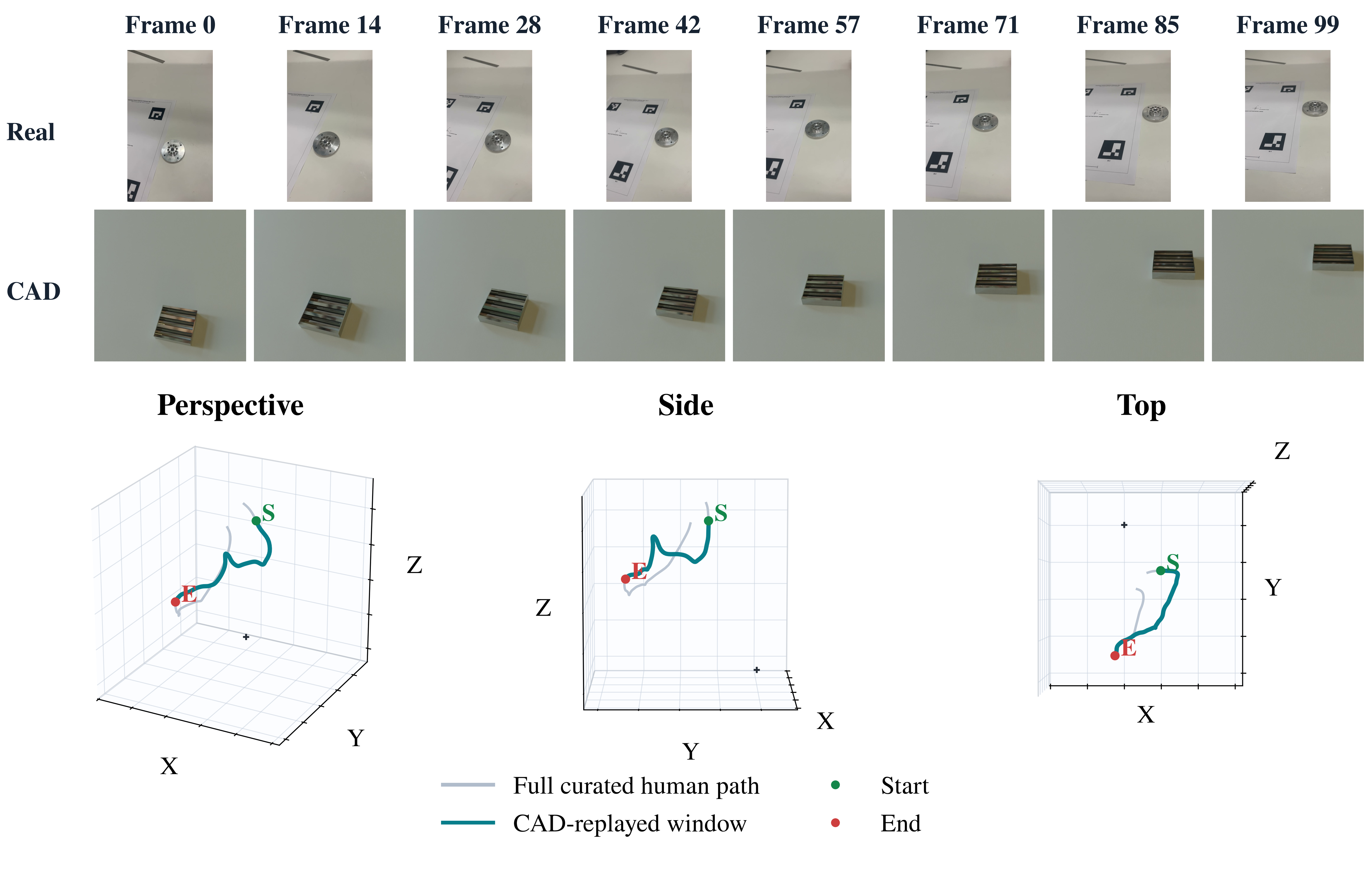}
    \caption{\textbf{Human camera trajectory reconstruction and transfer.} Eight frames from an original participant recording are paired with eight synthetic views of a battery-holder CAD model, rendered along the transferred trajectory. The recorded frames correspond approximately in time to the replay poses. Perspective, side, and top views show the same COLMAP-reconstructed, object-centric, scale-normalized camera path with identical coordinate limits. Gray indicates the full curated trajectory; teal marks the selected 100-pose replay window; green and red mark its start and end; and the black cross denotes the object origin. The physical and synthetic objects intentionally differ: camera motion, not object geometry, is transferred.}
    \label{fig:sup_trajectory_transfer}
\end{figure*}

\Cref{fig:sup_trajectory_transfer} illustrates how a reconstructed human camera path is replayed around a different CAD object. The transfer preserves camera motion rather than the geometry of the recorded physical object.

\subsection{Certified operation-specific supervision}
\label{app:sup_vis_supervision}
\begin{figure*}[!tp]
    \centering
    \includegraphics[width=\textwidth,height=0.70\textheight,keepaspectratio]{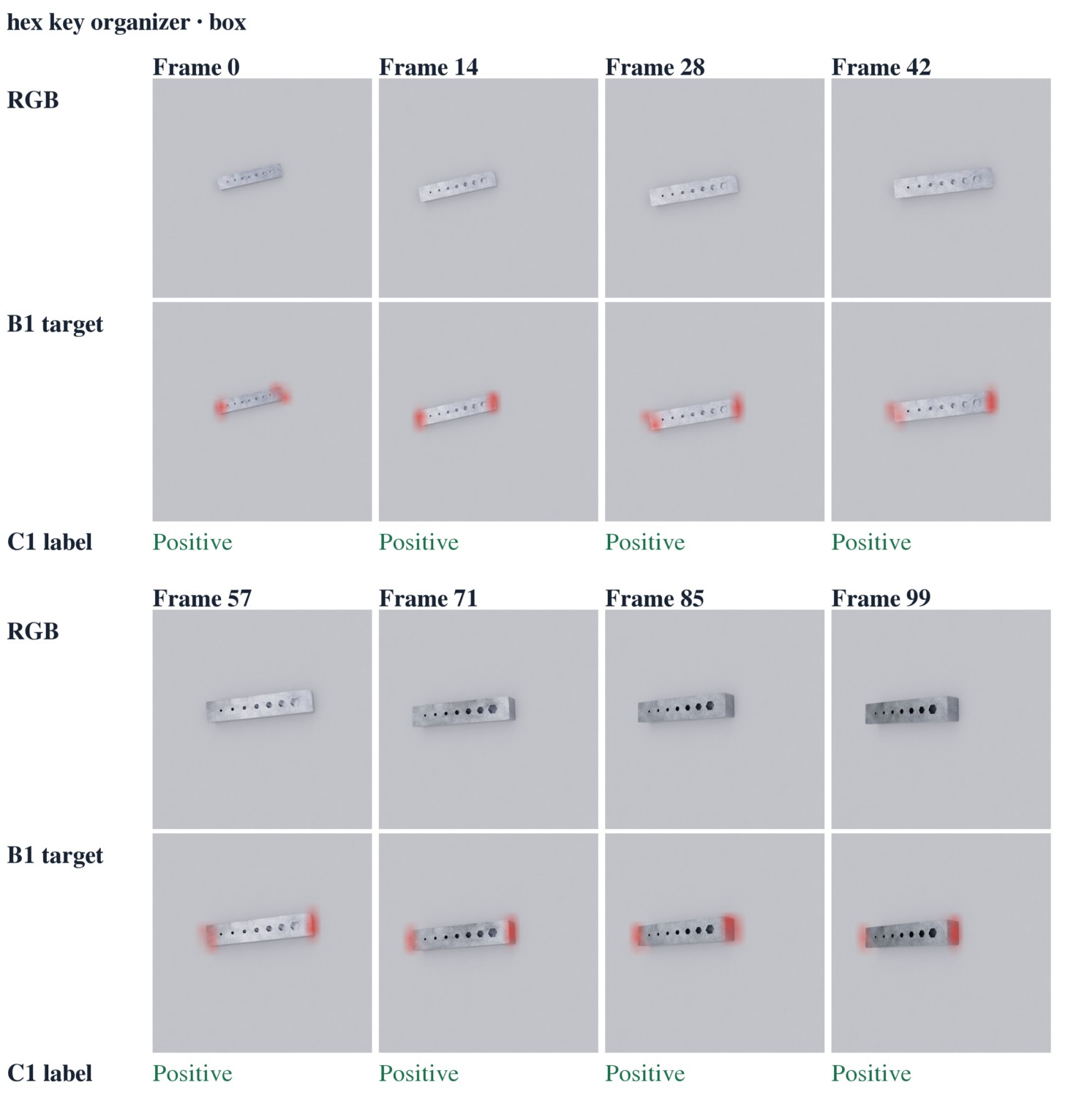}
    \caption{\textbf{Certified operation-specific supervision for a hex key organizer.} Eight RGB views from the training partition are paired with certified B1 targets for an intervention on a \texttt{box} operation. Red overlays highlight registered foreground-mask changes concentrated near the organizer ends. All eight operation--view pairs have certified positive C1 labels. Each evidence map is independently scaled for visualization.}
    \label{fig:sup_hex_key_certified}
\end{figure*}

\begin{figure*}[!tp]
    \centering
    \includegraphics[width=\textwidth,height=0.70\textheight,keepaspectratio]{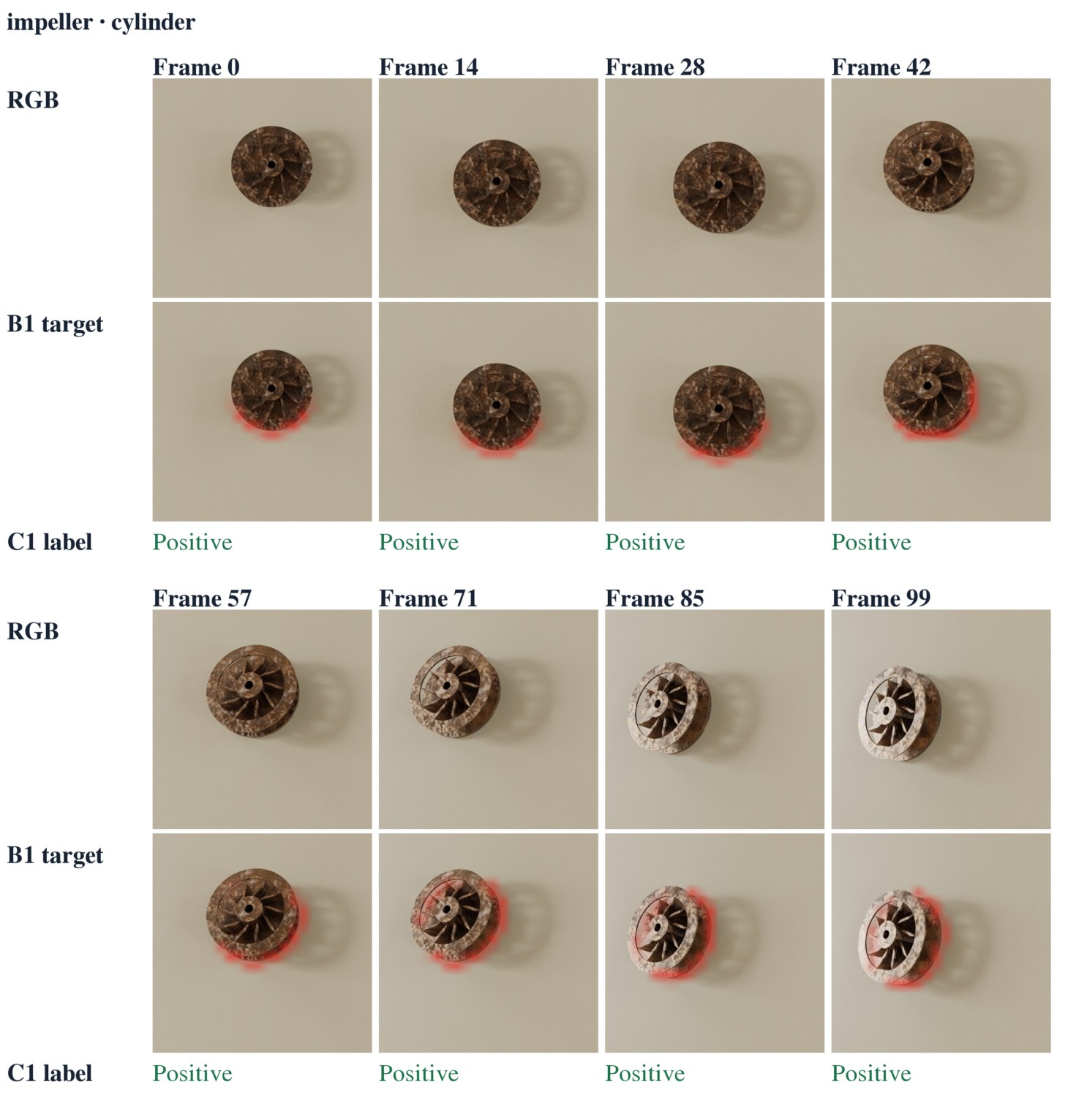}
    \caption{\textbf{Certified operation-specific supervision for an impeller.} Eight training RGB views are paired with certified B1 targets from an intervention on a \texttt{cylinder} operation. The red evidence primarily follows changes at the projected cylindrical boundary and varies across viewpoints. All eight operation--view pairs have certified positive C1 labels. The overlays show spatial distributions, not comparable absolute evidence magnitudes.}
    \label{fig:sup_impeller_certified}
\end{figure*}

\Cref{fig:sup_hex_key_certified,fig:sup_impeller_certified} show certified training targets for two CAD families and operation classes. Each example uses eight uniformly selected frames (indices 0, 14, 28, 42, 57, 71, 85, and 99). The B1 maps represent registered foreground-mask differences induced by a valid local CAD source edit on a $24\times24$ patch grid; red overlays are normalized individually by their maximum for display. These are certified supervision targets, \emph{not} predicted maps or attention weights.

\subsection{Family-level reconstruction reliability}
\label{app:sup_vis_family}
\begin{figure*}[!tp]
    \centering
    \includegraphics[width=\textwidth,height=0.68\textheight,keepaspectratio]{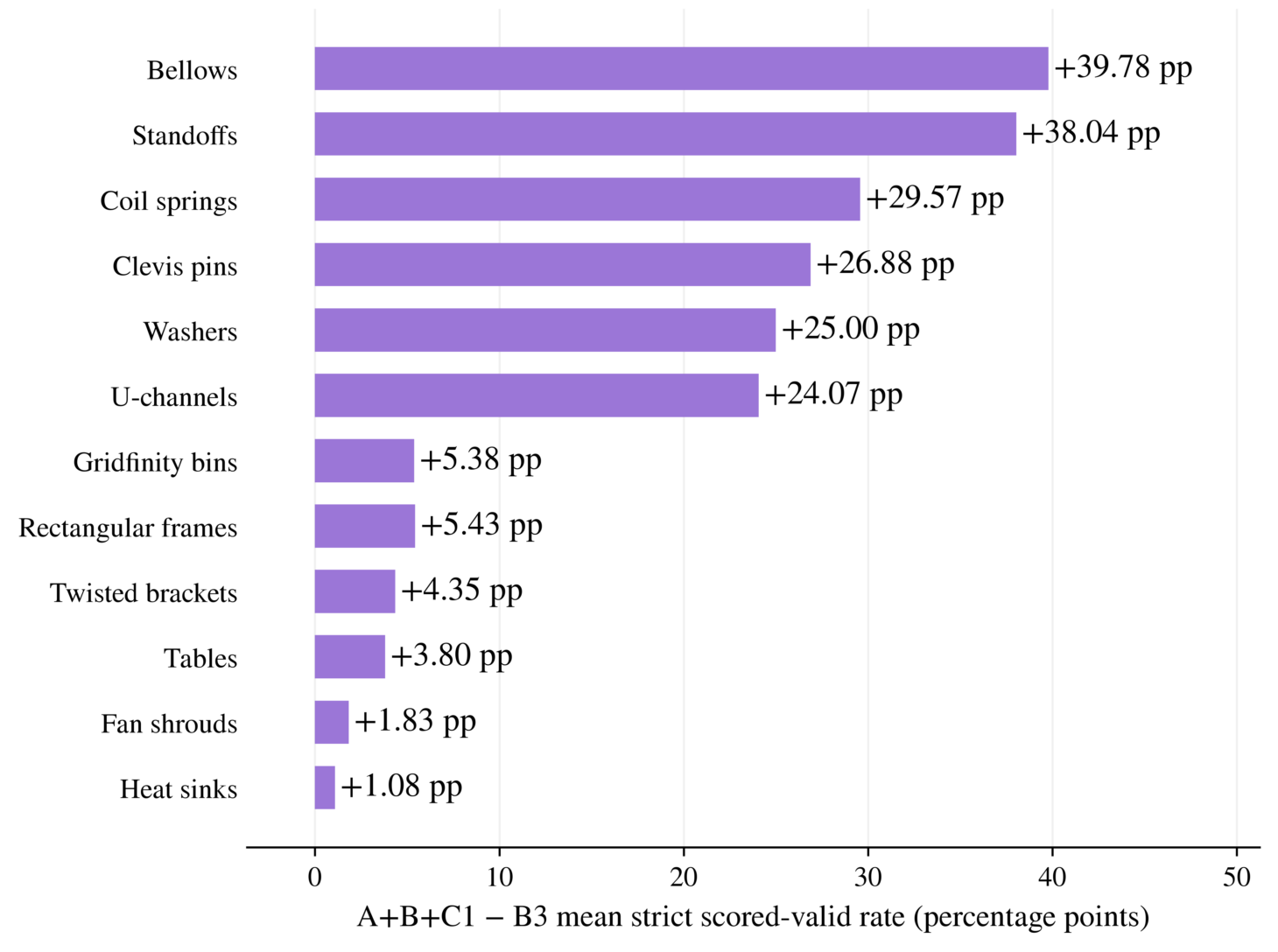}
    \caption{\textbf{Family-level reconstruction reliability.} Difference in mean strict scored-valid reconstruction rate between A+B+C1 and B3 across the 12 CAD families represented in the 1,088-object reference-valid test cohort. Values are averaged over training seeds 42 and 2027 and expressed in percentage points. All 12 family means improve; the largest gains occur for bellows, standoffs, and coil springs. Per-seed results are reported in \cref{tab:sup_family_validity}.}
    \label{fig:sup_family_reliability}
\end{figure*}

\Cref{fig:sup_family_reliability} visualizes the family-level comparison in \cref{tab:sup_family_validity}. The two-seed mean strict scored-valid rate of A+B+C1 exceeds that of B3 in all 12 CAD families represented among the 1,088 reference-valid test objects. The largest mean differences occur for bellows, standoffs, and coil springs; the per-seed results remain available in \cref{tab:sup_family_validity}.

\clearpage

{
    \small
    \bibliographystyle{ieeenat_fullname}
    \bibliography{main}
}

\end{document}